\documentclass[11pt,a4paper]{article}
\usepackage[margin=26mm]{geometry}
\usepackage[T1]{fontenc}
\usepackage[utf8]{inputenc}
\usepackage{lmodern,microtype}
\usepackage{amsmath,amssymb,amsthm,mathtools,bm}
\usepackage{graphicx,booktabs,longtable,array,tabularx,multirow}
\usepackage{placeins}
\usepackage[dvipsnames]{xcolor}
\usepackage[round,authoryear]{natbib}
\usepackage{enumitem}
\usepackage{caption,subcaption}
\usepackage{hyperref}
\usepackage[nameinlink,noabbrev]{cleveref}
\hypersetup{colorlinks=true,linkcolor=MidnightBlue,citecolor=MidnightBlue,urlcolor=MidnightBlue}
\hypersetup{pdftitle={Implementing Equivariant Neural Networks: A Survey of Representations, Operators, and Readouts},pdfauthor={Xuan Mingzhe}}
\setlist{nosep,leftmargin=*}
\graphicspath{{figures/}}
\newcommand{\statusicon}[1]{\raisebox{-.45ex}{\includegraphics[height=2.35ex]{icon_#1.pdf}}}
\newcolumntype{P}[1]{>{\raggedright\arraybackslash}p{#1}}
\newcolumntype{Y}{>{\raggedright\arraybackslash}X}
\newcommand{\R}{\mathbb R}
\newcommand{\C}{\mathbb C}
\newcommand{\N}{\mathbb N}
\newcommand{\SO}{\mathrm{SO}}
\newcommand{\OO}{\mathrm{O}}
\newcommand{\SE}{\mathrm{SE}}
\newcommand{\EE}{\mathrm{E}}
\newcommand{\STF}{\operatorname{STF}}
\newcommand{\Sym}{\operatorname{Sym}}
\newcommand{\Hom}{\operatorname{Hom}}
\newcommand{\Fix}{\operatorname{Fix}}
\newcommand{\tr}{\operatorname{tr}}
\newcommand{\diag}{\operatorname{diag}}
\newcommand{\rank}{\operatorname{rank}}

\newcommand{\Span}{\operatorname{span}}
\newcommand{\Id}{\mathrm I}
\newcommand{\dd}{\,\mathrm d}
\newcommand{\cH}{\mathcal H}
\newcommand{\cD}{\mathcal D}
\newcommand{\cN}{\mathcal N}
\newcommand{\cg}{\mathrm{CG}}
\newcommand{\norm}[1]{\left\lVert#1\right\rVert}
\newcommand{\ip}[2]{\left\langle#1,#2\right\rangle}
\newcommand{\model}[1]{\textsc{#1}}
\newtheorem{proposition}{Proposition}[section]

\theoremstyle{definition}

\theoremstyle{remark}

\title{Implementing Equivariant Neural Networks:\\
A Survey of Representations, Operators, and Readouts}
\author{Xuan Mingzhe\\[3pt]
\small University of Science and Technology of China\\
\small\texttt{xuanmingzhe@mail.ustc.edu.cn}}
\date{}
\begin{document}
\maketitle
\begin{abstract}
Equivariant neural networks encode how predictions must change when an input
is transformed. Their implementations nevertheless differ in a more consequential
respect: which geometric information they store, which interactions they permit,
and which outputs they can recover. This survey develops a mathematical account
of these choices, emphasizing three-dimensional geometry while connecting
Euclidean point clouds to group signals and fields on manifolds. We organize
the subject around feature representations, equivariant operators, and readout
maps, and use this organization to relate invariant and scalar--vector networks,
irreducible and Cartesian tensor networks, group convolutions, local frames,
geometric algebras, and implicit directional fields. Throughout, we distinguish
equivalent coordinate realizations from restricted operator families, exact
continuous constructions from their discretizations, and equivariant outputs
from additional physical properties such as conservativity. Low-order
decompositions and symmetric configurations expose differences that architectural
names can obscure. A common account of angular bandwidth, multiplicity, body
order, output size, and numerical error then supplies conditions for meaningful
comparisons of expressivity and computational cost. Elementary defect bounds
and a reproducible quadrature study illustrate how finite implementations
depart from continuous equivariance. The aim is to make the
mathematics sufficiently explicit to guide implementation without identifying
equivariance alone with information preservation, universality, or efficiency.
\end{abstract}
\tableofcontents
\section{Introduction and scope}\label{sec:intro}

A molecule does not acquire a different energy when the laboratory axes are
rotated. Its force vectors, however, must rotate with those axes. This distinction
between invariant quantities and equivariant quantities motivates a large family
of neural architectures. The same principle appears in point-cloud processing,
protein modeling, physical simulation, spherical signals, and learning on
manifolds. Group theory specifies the transformation law; it does not, by itself,
specify how a network should compute.

This gap matters in practice. Two networks may store the same irreducible
representations and yet allow different interactions between them. A Cartesian
matrix can encode irreducible coefficients without introducing a new geometric
representation. A direction-dependent scalar function can contain high angular
frequencies without providing independent control of every coefficient at those
frequencies. An equivariant vector head can obey every rotation test while
failing to be the gradient of any energy. These distinctions determine what a
model can represent and what an implementation must actually compute.

We therefore organize this survey around a concrete question:
\begin{quote}
\emph{What information is carried by an equivariant network, what interactions
can change that information, and what can its output map recover?}
\end{quote}
The question leads to three complementary objects: a representation space, an
operator family, and a readout map. A fourth object, the numerical realization,
determines how closely a finite implementation obeys the mathematical
construction. Keeping these objects separate makes it possible to compare
methods expressed in substantially different notation.

\begin{figure}[htbp]
 \centering
 \includegraphics[width=\linewidth]{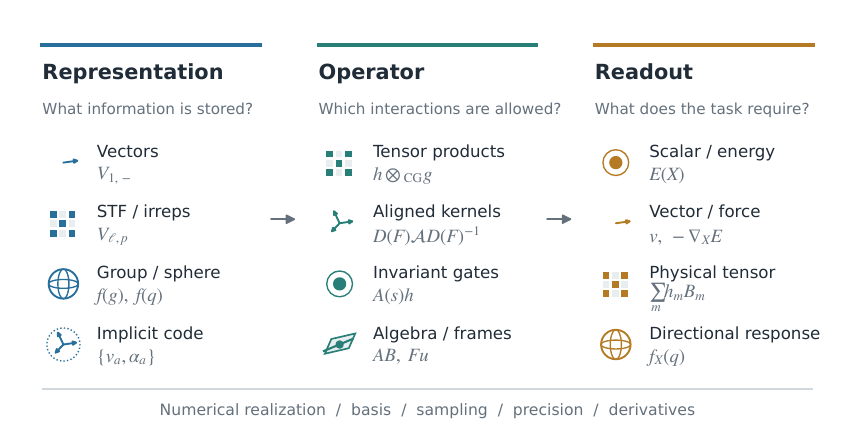}
 \caption{An equivariant implementation is specified by its feature carrier,
 allowed interactions, and output map. These choices are related but independent:
 a coordinate change can preserve the representation while a restricted product
 changes the operator family. Numerical realization acts on all three stages.
 The categories shown are overlapping construction choices.}
 \label{fig:design}
\end{figure}

\subsection{Scope and relation to existing accounts}

The main setting is three-dimensional Euclidean geometry: typed point
configurations, neighborhoods, graphs, and tensor-valued outputs. Translation
and node permutations are treated together with rotations and, when appropriate,
reflections. Planar signals, spherical functions, general Lie groups, and
gauge-equivariant fields provide the broader context. We do not attempt an
application-by-application inventory of geometric learning, nor a survey of
every architecture that uses spatial information.

Geometric deep learning provides an extensive unifying account of grids, groups,
graphs, geodesics, and gauges \citep{bronstein2021}. Mathematical treatments
develop the geometry and representation theory of equivariant fields
\citep{gerken2025}. Surveys of geometric graph networks organize models and
applications \citep{han2022}, while recent tutorials connect rotational
equivariance to spherical harmonics, tensor products, and canonicalization
\citep{lippmann2026}. A separate literature reviews group convolution
\citep{basheer2024}. Rotation-focused surveys also classify invariant and
equivariant mechanisms across 3D applications \citep{fei2024}, while
geometric-algebra surveys examine multivector constructions and their
practical evidence \citep{zhong2026}. Our emphasis is the interface between mathematical
construction and implementation: the distinction between a change of coordinates
and a change of admissible operators; the conditions under which a readout exists;
and the assumptions needed to compare computation.

\begin{table}[htbp]
\centering\small
\caption{Complementary perspectives in selected surveys and tutorials.
The last row states the organizing question of this review; it does not
claim that the individual distinctions are new.}
\label{tab:surveys}
\begin{tabularx}{\linewidth}{@{}P{.29\linewidth}YY@{}}
\toprule
Account & Organizing perspective & Relation to this review\\\midrule
\citet{bronstein2021} & Geometric domains and shared inductive biases &
Broad context for the constructions\\
\citet{gerken2025,lippmann2026} & Geometry, representation theory, and
rotational-equivariance mathematics & Foundations for explicit operator
and readout descriptions\\
\citet{han2022,fei2024} & Geometric graph / 3D model families and applications &
Architectural context for mechanism-level comparisons\\
\citet{basheer2024,zhong2026} & Group convolutions or geometric algebras &
Detailed accounts of particular construction routes\\
This review & Carriers, admissible operators, readouts, and numerical
realization & What remains equivalent, what is restricted, and what
computational task is actually compared\\
\bottomrule
\end{tabularx}
\end{table}

This emphasis also draws on more specific analyses. Group convolutions and
steerable kernels can be related through harmonic analysis
\citep{poulenard2022}. Different accelerated tensor products need not retain the
same interactions \citep{xie2025}. Canonicalization can conflict with continuity
on domains containing symmetric configurations \citep{dym2024}. These results
are not isolated exceptions. They illustrate why implementation choices belong
in the mathematical description of a network.

\subsection{Organization and conventions for comparing methods}

We use three levels of description. An \emph{architecture} specifies a composite
model, including feature initialization, repeated updates, and task outputs. An
\emph{operator family} specifies admissible maps between representations, such as
Clebsch--Gordan coupling or an invariantly conditioned channel map. A
\emph{computational strategy} specifies how such maps are evaluated, for example
through an aligned edge frame or a Fourier transform. A method can contribute at
more than one level, but those levels should not be interchanged.

For each family we identify its input and symmetry group, feature carrier,
core update, equivariance argument, output interface, and limitations.
Displayed architecture equations isolate the geometric mechanism and may
suppress residual connections, normalization, and scalar multilayer perceptrons
(MLPs). They are structural descriptions in common notation, rather than
claims that every released implementation uses the same layer ordering.
An output head introduced only as a compatible extension is identified as such.

Our literature selection is thematic. It includes foundational constructions,
representative architectures spanning the construction mechanisms, and work
that establishes an equivalence, limitation, or computational
alternative needed for comparison. Primary papers support architectural and
theoretical claims; software documentation supports implementation-specific
interfaces. This is a structured narrative survey, without a claim of exhaustive
database retrieval or a meta-analysis of benchmark scores. The literature
cutoff for this version is 4 November 2026.
Analytic diagrams and a controlled quadrature experiment supplement the
literature synthesis. The experiment isolates numerical equivariance
error; it is not a trained-architecture benchmark.

The central comparisons concern mathematical tasks before they concern speed.
When two methods compute different output spaces or use different sets of
coupling weights, a runtime difference describes a tradeoff between model
families. When both compute the same operator to a specified tolerance, a
runtime difference can establish an algorithmic improvement. Both comparisons
are useful, provided their premises are explicit.

\subsection{A running example: information that survives a representation}
\label{sec:tetra-intro}

Consider the four unit vectors pointing to the vertices of a regular tetrahedron,
\begin{equation}\label{eq:tetra}
 v_1=\frac{(1,1,1)}{\sqrt3},\quad
 v_2=\frac{(1,-1,-1)}{\sqrt3},\quad
 v_3=\frac{(-1,1,-1)}{\sqrt3},\quad
 v_4=\frac{(-1,-1,1)}{\sqrt3}.
\end{equation}
Their sum is zero, but their third directional moment is not:
\begin{equation}\label{eq:tetra-moment}
 \sum_{a=1}^4v_a=0,\qquad
 \sum_{a=1}^4(v_a^\top q)^3=\frac{8}{\sqrt3}q_xq_yq_z .
\end{equation}
The right-hand side is a nonzero harmonic polynomial of degree three.
Compressing this neighborhood into its vector sum loses information that a
degree-three tensor or a directional field can retain. Conversely, symmetry
forces an invariantly pooled vector at the center to vanish. A zero central
vector is therefore not evidence of a failure of equivariance or of prediction.
The appropriate distinction is between information lost by a specified
aggregation and information forbidden in a specified output representation.
We return to this example when comparing expressivity.

\begin{figure}[htbp]
 \centering
 \includegraphics[width=.94\linewidth]{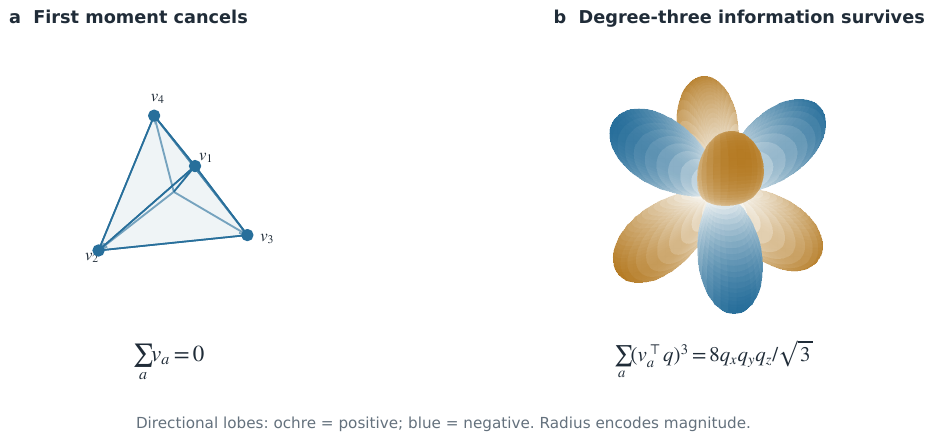}
 \caption{A tetrahedral neighborhood has zero first moment but a nonzero
 degree-three harmonic response. In the right panel, radius indicates
 response magnitude; ochre is positive and blue negative. This separates loss in a vector-sum
 summary from a symmetry-imposed zero vector output.}
 \label{fig:tetrahedron}
\end{figure}

\FloatBarrier

\section{Mathematical foundations and conventions}\label{sec:foundations}

The notation below is deliberately explicit about the distinction between
geometric objects and their coordinates. Most implementation errors arise at
interfaces: a change between real and complex bases, a different convention for
active rotation, or an output interpreted with the wrong parity.

\begin{figure}[tb]
\centering
\includegraphics[width=\linewidth]{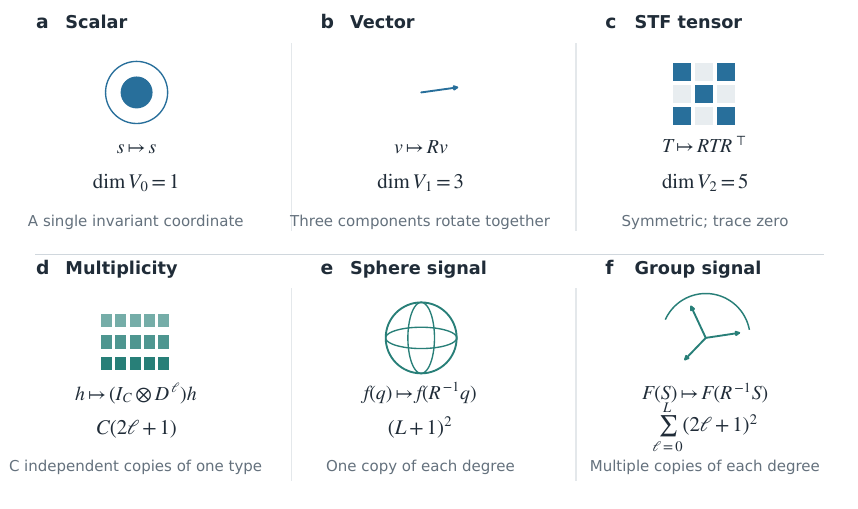}
\caption{Geometric meaning of feature-space icons. A scalar, vector, and
rank-two STF tensor have one, three, and five independent coordinates.
Multiplicity counts copies of a type; it is separate from the geometric
indices transformed by $D^\ell$. Sphere and rotation-group signals have
different multiplicities and bandwidth-dependent state sizes. The final
panel's geometric glyph indicates an orientation argument, not a
particular Euler-angle parameterization. Counts are for one value channel,
proper rotations, and degrees $0,\ldots,L$.}
\label{fig:feature-atlas}
\end{figure}

\subsection{Configurations, translations, and permutations}

For a fixed number of sites, let
\begin{equation}
 \mathcal M_N=\{X=(x_1,\ldots,x_N)\in(\R^3)^N:x_i\ne x_j
 \text{ for }i\ne j\},\qquad z\in\mathcal A^N ,
\end{equation}
where $\mathcal A$ is a finite set of types. The exclusion of collisions is needed
only for constructions that divide by a distance. $\mathcal M_N$ is an open
$3N$-dimensional manifold. Unlabeled configurations are obtained by a permutation
quotient; further quotienting by rotations introduces nontrivial stabilizers.
Such quotient spaces need not be smooth manifolds everywhere.

Write $\EE(3)=\R^3\rtimes\OO(3)$ and
$\mathcal G=\EE(3)\times S_N$. Our action is
\begin{equation}\label{eq:configuration-action}
 (gX)_i=Qx_{\pi^{-1}(i)}+t,\qquad
 (gz)_i=z_{\pi^{-1}(i)},\qquad g=(Q,t,\pi).
\end{equation}
Types move with the sites. If the type array is held fixed, the allowed
permutations are its type-preserving subgroup. The Euclidean group is a
semidirect product, since
$(Q,t)(Q',t')=(QQ',Qt'+t)$.
For an edge from $i$ to $j$ we use
\begin{equation}\label{eq:edge}
 r_{ij}=x_j-x_i,\qquad d_{ij}=\norm{r_{ij}},\qquad
 u_{ij}=r_{ij}/d_{ij}\quad(d_{ij}>0).
\end{equation}
The displacement and direction transform by $Q$, while $d_{ij}$ is invariant.
An ambient displacement is not generally a tangent vector to the sphere at
its normalized direction:
$T_uS^2=\{w\in\R^3:u^\top w=0\}$.
Scalar spherical functions, tangent fields, and ambient vectors are therefore
different geometric carriers.

The edge rule is part of the construction. A distance cutoff is invariant under
rigid motions, but coordinate-dependent tie-breaking in a nearest-neighbor
selection can break equivariance before a neural layer is applied. Smoothness at
cutoffs and behavior at collisions are additional questions. For a periodic
system with cell vectors in the columns of $A$, the relevant displacement is
$x_j-x_i+An$ with $n\in\mathbb Z^3$; rotating the system requires $A\mapsto QA$.

\subsection{Representations and output actions}

A representation is a homomorphism $\rho:G\to\mathrm{GL}(V)$. A map from a
$G$-space $\mathcal X$ to $V$ is equivariant when
\begin{equation}\label{eq:equivariance}
 F(gX)=\rho(g)F(X).
\end{equation}
The input need not be a vector space. Invariance is the case of the trivial
output representation. For node-wise vectors, the permutation acts as well:
$F_i(gX)=QF_{\pi^{-1}(i)}(X)$. Absolute positions have an affine action:
\begin{equation}\label{eq:affine}
 \widehat x_i(gX)=Q\widehat x_{\pi^{-1}(i)}(X)+t.
\end{equation}
A displacement head obeying a linear transformation law becomes a position head
only after adding an appropriate translation-covariant anchor.

All real representations used for rotations below are orthogonal. Complex
representations are unitary, with inner product
$\ip{f}{g}=\int\overline{f(u)}g(u)\dd\Omega(u)$.
We use $^\top$ for transpose, $^\dagger$ for conjugate transpose, and an overbar
for entrywise conjugation.

\subsection{Rotations, reflections, and parity}\label{sec:parity}

Every $Q\in\OO(3)$ has a unique factorization
$Q=(-\Id)^\epsilon R$ with $R\in\SO(3)$ and $\epsilon\in\{0,1\}$.
The resulting direct-product description is particular to odd dimension.
The real integer-angular-momentum irreducible representations (irreps) of
$\OO(3)$ have labels $(\ell,p)$:
\begin{equation}\label{eq:parity}
 D^{\ell,p}(Q)=p^\epsilon D^\ell(R),\qquad
 \ell\in\N_0,\quad p\in\{+1,-1\},\quad \dim V_{\ell,p}=2\ell+1 .
\end{equation}
Ordinary scalars, pseudoscalars, polar vectors, and axial vectors have labels
$(0,+)$, $(0,-)$, $(1,-)$, and $(1,+)$, respectively.
Angular degree and inversion parity are independent labels.
The usual degree-$\ell$ spherical harmonic embedding has parity $(-1)^\ell$,
but a learned irrep of degree $\ell$ can have either parity
\citep{geiger2022,e3nnirreps}.

For example,
\begin{equation}\label{eq:cross-parity}
 (Qa)\times(Qb)=\det(Q)Q(a\times b).
\end{equation}
The cross product of two polar vectors is axial.
The triple product $a^\top(b\times c)$ is a pseudoscalar and distinguishes
orientations that a Gram matrix cannot distinguish. Restricting to $\SO(3)$
removes the distinction between polar and axial copies of the same irrep.
Choosing $\SO(3)$ or $\OO(3)$ is therefore a modeling decision with consequences
for chirality.

\begin{figure}[tb]
 \centering
 \includegraphics[width=\linewidth]{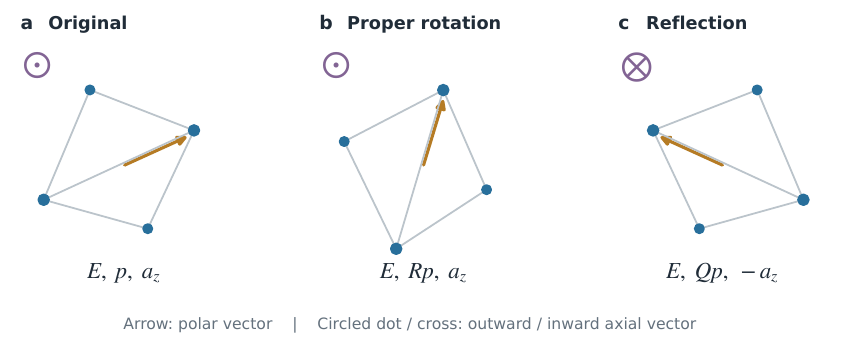}
 \caption{An asymmetric planar configuration under a proper rotation and an
 in-plane reflection, embedded in three dimensions. The invariant scalar is
 unchanged, the polar vector follows the transformation, and the normal axial
 vector has the additional determinant factor. The symbols indicate the
 outward or inward direction of that axial vector.}
 \label{fig:symmetry}
\end{figure}

\subsection{Spherical harmonics and coefficient conventions}

The rotation action on a scalar spherical function is the pullback
$(\rho(R)f)(u)=f(R^{-1}u)$. With orthonormal complex spherical harmonics
$Y_{\ell m}$, define $D^\ell$ by
\begin{equation}\label{eq:complex-convention}
 Y_{\ell m}(R^{-1}u)=\sum_n D^\ell_{nm}(R)Y_{\ell n}(u).
\end{equation}
Then
\begin{equation}
 f(u)=\sum_{\ell,m}a_{\ell m}Y_{\ell m}(u),\quad
 a_{\ell m}=\int\overline{Y_{\ell m}(u)}f(u)\dd\Omega(u),\quad
 a_\ell\mapsto D^\ell(R)a_\ell .
\end{equation}
The \emph{evaluation} column obeys
$Y_\ell(Ru)=\overline{D^\ell(R)}Y_\ell(u)$ under this convention.
Its complex conjugate transforms like the coefficient column. Confusing
evaluation and coefficient columns is harmless only after a compatible real
basis has been chosen.

Since $S^2=\SO(3)/\SO(2)$, harmonic analysis gives
\begin{equation}
 L^2(S^2,\C)=\widehat{\bigoplus}_{\ell=0}^\infty V_\ell .
\end{equation}
The sum is a Hilbert-space completion and a general $L^2$ expansion converges in
mean square. In contrast, $L^2(\SO(3))$ contains the full matrix-coefficient
blocks, with $(2\ell+1)^2$ coordinates at degree $\ell$.
These are different function spaces and have different bandlimited dimensions.

Except where a complex convention is being checked, we use real orthonormal
harmonics $y_\ell(u)$ and real orthogonal $D^\ell(R)$ such that
\begin{equation}\label{eq:real-harmonics}
 y_\ell(Ru)=D^\ell(R)y_\ell(u),\qquad
 y_1(u)=\sqrt{\frac{3}{4\pi}}\,u,\qquad D^1(R)=R .
\end{equation}
The addition theorem is
\begin{equation}\label{eq:addition}
 y_\ell(u)^\top y_\ell(v)=\frac{2\ell+1}{4\pi}P_\ell(u^\top v).
\end{equation}
Normalization and conjugation identities follow the conventions in
\citet{dlmf1430}; a library can use a different order, phase, or normalization.
An invertible conversion $B_\ell$ must satisfy
$B_\ell D^\ell_{\rm library}(R)=D^\ell_{\rm here}(R)B_\ell$.
The coupling tensors must be transformed with the same conversion.

A point direction also defines a distribution $\delta_{u_0}$, whose complex
harmonic coefficients are $\overline{Y_{\ell m}(u_0)}$ by distributional
pairing. It is not an $L^2$ function. Its degree-$L$ truncation has the smooth
kernel
\begin{equation}\label{eq:delta}
 \delta_{u_0}^{(L)}(u)
 =\sum_{\ell=0}^L\frac{2\ell+1}{4\pi}P_\ell(u^\top u_0),\qquad
 \norm{\delta_{u_0}^{(L)}}_{L^2}^2=\frac{(L+1)^2}{4\pi}.
\end{equation}
Thus a harmonic direction embedding is a constrained nonlinear embedding of
a two-dimensional sphere, not a reversible conversion of a vector into
arbitrarily chosen high-dimensional coefficients.

\subsection{Multiplicity spaces and linear intertwiners}

A finite feature space is
\begin{equation}\label{eq:feature-space}
 \cH=\bigoplus_{\ell=0}^L\bigoplus_{p=\pm1}
       \R^{C_{\ell,p}}\otimes V_{\ell,p},\qquad
 \cD(Q)=\bigoplus_{\ell,p}\Id_{C_{\ell,p}}\otimes D^{\ell,p}(Q).
\end{equation}
The multiplicity index $c$ counts copies of the same irrep. The geometric index
$m$ indexes coordinates inside each copy. Rotation mixes $m$ but leaves $c$
unchanged. In particular,
\begin{equation}
 \dim\cH=\sum_{\ell,p}C_{\ell,p}(2\ell+1).
\end{equation}
One copy per degree with one parity has dimension $(L+1)^2$.
Bandwidth $L$, multiplicity $C_{\ell,p}$, Cartesian rank, correlation order,
and message-passing depth measure different aspects of capacity.
The degree-indexed direct sum is not an ordinary graded algebra whose
product must have degree $\ell_1+\ell_2$: CG coupling produces the entire
admissible degree interval.

\begin{proposition}[Position-independent linear maps]\label{prop:schur}
An $\OO(3)$-equivariant linear map between spaces of the form
\eqref{eq:feature-space} has the form
\begin{equation}\label{eq:schur}
 A=\bigoplus_{\ell,p}W_{\ell,p}\otimes\Id_{2\ell+1},\qquad
 W_{\ell,p}\in\R^{C^{\rm out}_{\ell,p}\times C^{\rm in}_{\ell,p}}.
\end{equation}
An affine bias is allowed only in the $(0,+)$ subspace.
\end{proposition}
\begin{proof}
Integer-degree real rotation irreps are of real type. Schur's lemma makes the
intertwiner space between inequivalent irreps zero and the endomorphism space
of an irrep the real scalar multiples of the identity. Multiplicity spaces
remain unconstrained. An affine bias must be fixed by the output group action.
\end{proof}

For $\SO(3)$, copies with the same $\ell$ and either assigned parity can mix.
For general real groups, irreducible commuting algebras can also be complex or
quaternionic, so \cref{prop:schur} should not be exported unchanged to every group.
The result is about position-independent linear maps. A spatial kernel can
depend on a direction and must instead satisfy
\begin{equation}\label{eq:kernel-constraint}
 K(Qr)=D_{\rm out}(Q)K(r)D_{\rm in}(Q)^{-1}.
\end{equation}
Such a kernel need not have identical numerical entries for different
geometric components.

\subsection{Tensor products and their learnable freedom}\label{sec:cg}

The Clebsch--Gordan decomposition for $\SO(3)$ is
\begin{equation}\label{eq:cg-decomposition}
 V_{\ell_1}\otimes V_{\ell_2}
 \simeq \bigoplus_{\ell=|\ell_1-\ell_2|}^{\ell_1+\ell_2}V_\ell .
\end{equation}
Choose projection intertwiners $C^\ell_{\ell_1\ell_2}$ satisfying
\begin{equation}
 C^\ell_{\ell_1\ell_2}(D^{\ell_1}(R)\otimes D^{\ell_2}(R))
 =D^\ell(R)C^\ell_{\ell_1\ell_2}.
\end{equation}
We abbreviate
$[a\otimes_{\cg}b]_\ell=C^\ell_{\ell_1\ell_2}(a\otimes b)$.
The complete collection of projections is an orthogonal change of coordinates
in real orthonormal conventions. Discarding outputs is a projection and loses
information. For $\OO(3)$ the output parity must be $p=p_1p_2$.

With channel labels, the general bilinear equivariant layer is
\begin{equation}\label{eq:general-bilinear}
 z^{\ell,p}_{c}
 =\sum_{\substack{\ell_1,p_1,\ell_2,p_2\\
       |\ell_1-\ell_2|\leq\ell\leq\ell_1+\ell_2\\p_1p_2=p}}
   \ \sum_{a,b}
 W^{\ell_1p_1,\ell_2p_2;\ell p}_{ab,c}
 [h^{\ell_1,p_1}_a\otimes_{\cg}k^{\ell_2,p_2}_b]_\ell .
\end{equation}
For a fixed admissible triple of irreps the geometric intertwiner has one
degree of freedom, but multiplicity weights and different triples can vary
independently. This parameter space is the reference against which path
pruning, channel factorization, matrix products, and scalar spherical
multiplication should be assessed \citep{e3nntensor,xie2025}.

\section{A unified view of equivariant architectures}\label{sec:unified}

Once the feature action is fixed, a network is built from intertwiners,
invariantly conditioned maps, and aggregation. Readout then connects the
feature action to the quantity being predicted. This section gives the
interfaces used in the method-specific sections.

\subsection{Equivariant message passing}

Let $a_{ij}$ be invariant edge data and let $W$ depend only on $d_{ij}$,
$a_{ij}$, and any additional invariant state. A representative tensor message is
\begin{equation}\label{eq:unified-message}
 m_{ij,c}^{\ell,p}
 =\sum_{\ell_1,p_1,\ell_2,a}
 W^{\ell_1p_1,\ell_2;\ell p}_{a,c}(d_{ij},a_{ij})
 C^\ell_{\ell_1\ell_2}
 \big(h_{j,a}^{\ell_1,p_1}\otimes y_{\ell_2}(u_{ij})\big),
\end{equation}
where only triangle-admissible terms with $p=p_1(-1)^{\ell_2}$ are included.
Node updates have the form
\begin{equation}\label{eq:aggregate}
 M_i=\sum_{j\in\cN(i)}m_{ij},\qquad h'_i=\Phi(h_i,M_i).
\end{equation}

\begin{proposition}[Composition of equivariant messages]\label{prop:messages}
Suppose the neighborhood rule commutes with rigid motions and permutations,
$W$ is invariant, and $\Phi$ is equivariant. Then
\eqref{eq:unified-message}--\eqref{eq:aggregate} define a geometrically and
permutation-equivariant node update.
\end{proposition}
\begin{proof}
Harmonic embeddings transform by $D^{\ell_2}$, while the node features transform
by $D^{\ell_1,p_1}$. The CG identity converts their product action to the
output action. Invariant weights are unchanged. Relabeling reindexes the
neighbor sum, and the geometric action is linear, so it commutes with the sum.
The final equivariant map $\Phi$ preserves the property.
\end{proof}

An invariant scalar normalizer preserves this proof. A maximum selected by a
fixed Cartesian component generally does not. Features can live on nodes,
edges, tuples, or group elements; the same proof applies once the relevant
index action and admissible aggregation are supplied.

\subsection{Nonlinearity, normalization, and attention}

An arbitrary scalar activation is legal on ordinary invariant scalars. An
entrywise activation on the $m$ components of a nontrivial irrep usually
fails to commute with rotations. For example, applying ReLU to a vector and
then rotating it does not generally give the same result as rotating first.
One safe alternative is an invariantly conditioned map:
\begin{equation}\label{eq:conditional}
 (h')_c^{\ell,p}=\sum_d A^{\ell,p}_{cd}(s)h_d^{\ell,p},\qquad s(gX)=s(X).
\end{equation}
Scalar gating and norm nonlinearities are special cases. The smooth form
$\gamma(\norm h^2,s)h$ avoids division at $h=0$.
If a norm-normalized form is used, its extension at zero must be specified.

For channels of equal degree and equal parity, Gram entries
$\ip{h_a^{\ell,p}}{h_b^{\ell,p}}$ are $\OO(3)$ invariants.
Opposite-parity pairings at the same degree are pseudoscalars.
Passing the latter through an unconstrained MLP does not preserve their type.
More generally, a gate of parity $q$ multiplying a feature of parity $p$
has output parity $pq$. The activation of a pseudoscalar must have a specified
even or odd parity if a definite output type is required \citep{e3nngate}.

Equivariant attention separates invariant weights from equivariant values.
If query and key belong to the same orthogonal representation with matching
parity, then
\begin{equation}\label{eq:attention}
 \alpha_{ij}=
 \frac{\exp(\ip{q_i}{k_{ij}})}
      {\sum_{k\in\cN(i)}\exp(\ip{q_i}{k_{ik}})},\qquad
 h'_i=\sum_{j\in\cN(i)}\alpha_{ij}v_{ij}
\end{equation}
is equivariant when $v_{ij}$ is equivariant.
The softmax is applied to invariant scores, rather than to geometric
components. Norm-based normalization likewise requires a common scalar scale
on each geometric block, with any learned shifts confined to allowed
invariant subspaces.

\subsection{Fixed tensor readout}

The space $\Sym^\ell_0(\R^3)$ of symmetric trace-free (STF) rank-$\ell$
Cartesian tensors realizes $V_\ell$ under proper rotations and has dimension
$2\ell+1$. Choose a Frobenius-orthonormal basis $B_m^{(\ell)}$ satisfying
\begin{equation}
 R^{\otimes\ell}B_m^{(\ell)}
 =\sum_n B_n^{(\ell)}D^\ell_{nm}(R).
\end{equation}
Then
\begin{equation}\label{eq:stf-readout}
 \mathcal B_\ell(h)=\sum_m h_mB_m^{(\ell)},\qquad
 \mathcal B_\ell(D^\ell(R)h)=R^{\otimes\ell}\mathcal B_\ell(h)
\end{equation}
is a fixed linear isomorphism. It changes coordinates while preserving all
information. The harmonics consistent with this STF basis are
\begin{equation}\label{eq:stf-harmonic}
 y_{\ell m}(u)=
 \sqrt{\frac{(2\ell+1)!!}{4\pi\,\ell!}}\,
 B_m^{(\ell)}:u^{\otimes\ell}.
\end{equation}
If the input parity is not $(-1)^\ell$, the Cartesian object is a
pseudotensor with an additional determinant factor, rather than an ordinary
polar tensor.

A general second-rank polar tensor has decomposition
\begin{equation}\label{eq:matrix-readout}
 T=\frac{s}{\sqrt3}\Id+\frac{[a]_\times}{\sqrt2}
      +\sum_{m=1}^5q_mB_m^{(2)},\qquad
 s\in V_{0,+},\ a\in V_{1,+},\ q\in V_{2,+},
\end{equation}
where $[a]_\times v=a\times v$.
Its nine degrees of freedom require $0_+\oplus1_+\oplus2_+$.
A pure $\ell=2$ feature supplies only the five-dimensional STF part.
An explicit basis and normalization checks are given in
\cref{app:stf}.

\begin{figure}[tb]
 \centering
 \includegraphics[width=\linewidth]{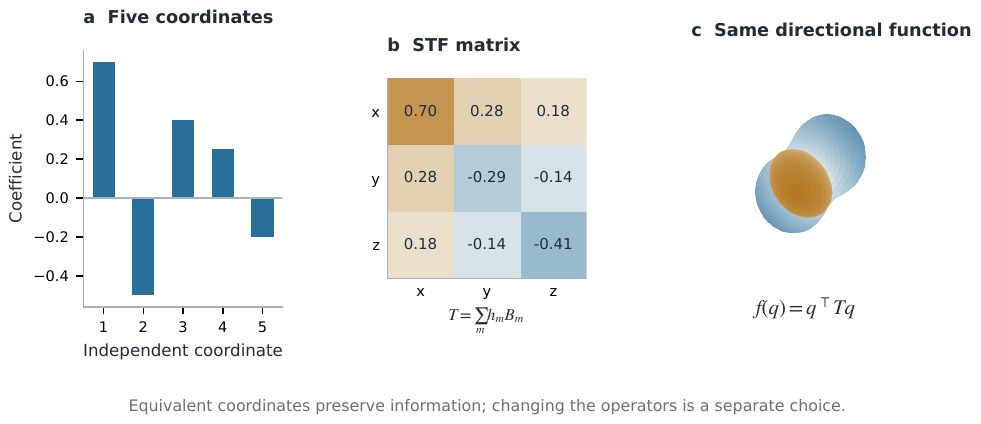}
 \caption{Three realizations of the same degree-two information: five
 coefficients in the STF basis of \cref{app:stf}, the corresponding STF
 matrix, and its quadratic directional function. The function panel uses
 ochre for positive values, blue for negative values, and a radial offset plus
 magnitude for visibility.
 The transformations between these representations are fixed linear
 isomorphisms onto the degree-two subspace.}
 \label{fig:basis}
\end{figure}

\subsection{Frame-dependent and coordinate readout}

Let a local orthogonal frame $F_i(X)$ be defined on a nondegenerate domain and
satisfy $F_i(RX)=RF_i(X)$ for proper rotations. Invariant local coordinates
$u_i$ give vector outputs $v_i=F_iu_i$, and local matrices give
$T_i=F_iA_iF_i^\top$. Unlike \eqref{eq:stf-readout}, this basis depends on
the input. If a frame can be replaced by $F_ih_i$ with residual gauge
$h_i$, the local coordinates must transform by $h_i^{-1}$ and the local matrix
by $h_i^{-1}A_ih_i^{-\top}$. Otherwise the output depends on the arbitrary
frame choice.

A frame constrained to $\SO(3)$ cannot obey $F(QX)=QF(X)$ for all reflections:
the right-hand side then has determinant $-1$. Reflection-equivariant
constructions need an $\OO(3)$ frame or explicit parity corrections.
For absolute positions, a translation-covariant anchor supplies the affine
part,
\begin{equation}
 \widehat x_i=c(X)+v_i(X),\qquad c(QX+t)=Qc(X)+t .
\end{equation}
Centroids and mass-weighted centers are examples when their weights are
invariant and their permutation behavior is respected.

\subsection{Energy gradients and physical consistency}

\begin{proposition}[Forces from an invariant energy]\label{prop:forces}
Let $E$ be continuously differentiable on an invariant open configuration
domain and satisfy $E(QX+t)=E(X)$. Then
\begin{equation}\label{eq:forces}
 F_i=-\nabla_{x_i}E,\qquad F_i(QX+t)=QF_i(X),\qquad
 \sum_iF_i=0,\qquad \sum_i x_i\times F_i=0.
\end{equation}
The torque statement uses invariance under all proper rotations.
\end{proposition}
\begin{proof}
Differentiating $E(QX+t)=E(X)$ with respect to $x_i$ gives
$Q^\top\nabla_{x'_i}E(X')=\nabla_{x_i}E(X)$.
Differentiation along a uniform translation gives $\sum_i\nabla_{x_i}E=0$.
An infinitesimal rotation $\delta x_i=\omega\times x_i$ gives
$0=\omega^\top\sum_i x_i\times\nabla_{x_i}E$ for every $\omega$.
\end{proof}

These conclusions concern an isolated invariant energy. External fields,
constraints, and anisotropic boundaries must be included in the input action.
A direct vector head can be equivariant without being conservative or having
zero net internal force. A continuously differentiable direct force field is
locally a gradient if its Jacobian has the required symmetry; global
conservativity additionally depends on the topology of the domain. Energy
differentiation also imposes smoothness and derivative-computation costs that
must appear in performance comparisons.

If the energy is differentiably expressed in all unordered pair distances,
let $\lambda_{ij}=\partial E/\partial d_{ij}=\lambda_{ji}$.
Then $F_i=\sum_{j\ne i}\lambda_{ij}u_{ij}$.
The symmetric coefficients can depend on the entire environment, so this
decomposition does not imply a pairwise-additive potential.
For $E\in C^2$, its coordinate Hessian blocks satisfy
\begin{equation}
 H_{ij}=\frac{\partial^2E}{\partial x_i\partial x_j},\qquad
 H_{ij}(QX+t)=QH_{ij}(X)Q^\top,\qquad
 \frac{\partial F_{i,a}}{\partial x_{j,b}}
 =\frac{\partial F_{j,b}}{\partial x_{i,a}}.
\end{equation}
These are coordinate-response tensors with a particular physical meaning.
Electrical polarizability instead requires the appropriate field variables
and energy derivatives; identical array dimensions do not identify those
quantities. Conservative energy gradients also do not describe every
dissipative, velocity-dependent, or externally driven equivariant vector field.

\subsection{Directional queries and integral readout}

An equivariant scalar directional field satisfies
\begin{equation}\label{eq:field-action}
 f_{QX}(u)=f_X(Q^{-1}u).
\end{equation}
The joint query $(X,q)\mapsto f_X(q)$ is invariant when both arguments rotate.
Under integrability assumptions, harmonic coefficients and STF moments are
\begin{equation}\label{eq:integral-readout}
 a_{\ell m}(X)=\int_{S^2}f_X(u)y_{\ell m}(u)\dd\Omega(u),\quad
 T_\ell(X)=\int_{S^2}f_X(u)\STF(u^{\otimes\ell})\dd\Omega(u).
\end{equation}
Changing variables $u=Qw$ proves their respective irrep and Cartesian
transformation laws. Fixed quadrature inherits exactness only on the function
space it integrates exactly. A nonpolynomial pointwise activation can generate
unbounded spectral support; a fixed finite grid is therefore not automatically
exact for the resulting continuous-rotation problem.

\subsection{Stabilizers constrain every output}\label{sec:stabilizers}

\begin{proposition}[Allowed outputs at symmetric inputs]\label{prop:stabilizer}
For an equivariant map $F$ and stabilizer
$G_X=\{g:gX=X\}$,
\begin{equation}\label{eq:stabilizer}
 F(X)\in\Fix(\rho(G_X)).
\end{equation}
\end{proposition}
\begin{proof}
For every $g\in G_X$, $F(X)=F(gX)=\rho(g)F(X)$.
\end{proof}

The stabilizer should include compensating permutations when the physical
input is an unordered typed configuration. At the center of a tetrahedrally
symmetric neighborhood, no nonzero vector is fixed by every symmetry, although
some higher-degree tensors are allowed. A deterministic equivariant model
cannot extract a unique oriented frame at such an input. This is a constraint
on the target action, shared by all architectures, and must be separated from
the information loss of a particular network.

\section{Invariant and scalar--vector constructions}\label{sec:scalar-vector}

An invariant hidden state does not imply a geometry-free model. Geometry may
remain in coordinates, edges, angles, or an uncontracted collection of vectors.
This section separates these carriers from the numerical values attached to
them, and general invariant-theoretic constructions from finite architectures.

\subsection{Gram invariants and scalarization}\label{sec:gram}

Let $V=[v_1,\ldots,v_K]\in\R^{3\times K}$ contain polar-vector inputs and
let $G=V^\top V$. The orthogonal invariant theorem states that polynomial
$\OO(3)$ invariants are generated by these pairwise inner products.
Polynomial polar-vector equivariants have the form
\begin{equation}\label{eq:scalarization}
 F(V)=\sum_{a=1}^K\alpha_a(G)v_a,\qquad
 s'=\phi(s,G),\qquad V'=VA(s,G).
\end{equation}
The coefficient functions in the polynomial statement can be chosen polynomial.
On appropriate compact invariant domains, polynomial approximation and
symmetrization connect these generating results to continuous approximation
\citep{villar2021}. This does not guarantee a globally continuous coefficient
selection for every continuous target on all rank-deficient inputs, or a small
network that learns it efficiently.

Equivariance follows from $G(QV)=G(V)$ and $(QV)A=Q(VA)$, without a Gram
inverse. A transformation fixing all input vectors must fix the output.
Reflecting a direction perpendicular to their span shows that a polar-vector
output must remain in that span. This is a necessary $\OO(3)$ constraint at
rank-deficient inputs. For $\SO(3)$, triple products
$\Delta_{abc}=\det[v_a,v_b,v_c]$ and cross products also enter:
\begin{equation}
 F(V)=\sum_a\alpha_a(G,\Delta)v_a+
       \sum_{a<b}\beta_{ab}(G,\Delta)(v_a\times v_b).
\end{equation}
For an $\OO(3)$ polar-vector target, the cross-product term requires an
odd-parity coefficient.

Second-rank polar outputs can be built as
$T=a_0(G)\Id+\sum_{ab}a_{ab}(G)v_av_b^\top$.
These outputs are already Cartesian. A scalar energy can instead be
differentiated as in \cref{prop:forces}.
Full Gram data cost $O(K^2)$ storage; triple products have $O(K^3)$ candidates.
Unordered vector inputs also require index-permutation constraints. Flattening
an ordered Gram matrix into an arbitrary MLP does not supply them.
Replacing the full vector set by a few sums is a further restriction that
need not retain the generating theorem's approximation guarantees.

\subsection{SchNet: invariant continuous filters}

\model{SchNet} maintains invariant atom features $h_i\in\R^C$, initialized
by a type embedding \citep{schutt2017}. Coordinates remain available to
generate radial filters. A structural interaction block is
\begin{equation}\label{eq:schnet}
 m_i=\sum_{j\in\cN(i)}w(d_{ij})\odot Wh_j,\qquad
 h'_i=h_i+\phi(m_i).
\end{equation}
The learned filter $w$ uses radial features and a cutoff.
Invariant arguments and shared neighbor summation establish the symmetry.
An atom-wise readout gives $E=\sum_i\varepsilon(h_i)$ and
$F_i=-\nabla_{x_i}E$. Force directions arise through coordinate derivatives;
three selected invariant channels cannot be reinterpreted as a vector by a
fixed linear map. A weighted edge-direction head is a separate extension.

Radial filtering avoids general angular couplings. Its limitations depend on
local aggregation and depth, rather than a universal absence of angular
information: full labeled distances determine a configuration up to orthogonal
transformations, and triangle distances determine angles. The relevant question
is which relations survive a particular finite computation. Force training
also has derivative costs beyond those of the scalar forward pass.

\subsection{SOAP: contracting an equivariant density}

The smooth overlap of atomic positions (SOAP) begins with a neighbor density
\citep{bartok2013},
\begin{equation}
 \rho_i(r)=\sum_j f_{\rm cut}(d_{ij})
             \exp\left(-\frac{\norm{r-r_{ij}}^2}{2\sigma^2}\right).
\end{equation}
Using radial functions orthonormal for $r^2\dd r$ and real harmonics gives
\begin{equation}
\rho_i(ru)=\sum_{n\ell m}c_{i,n\ell m}R_n(r)y_{\ell m}(u).
\end{equation}
Each $c_{i,n\ell}$ transforms by $D^\ell$; the power spectrum contracts
equal-degree blocks:
\begin{equation}\label{eq:soap}
 p_{i,nn'\ell}=\frac{1}{\sqrt{2\ell+1}}
                 c_{i,n\ell}^\top c_{i,n'\ell}.
\end{equation}
Orthogonality proves invariance. With normalized Haar measure, the rotation
average of the squared density overlap equals the power-spectrum inner product.
Finite-basis equality refers to the correspondingly truncated densities.
Species-resolved overlap requires cross-species entries
$p^{\alpha\beta}_{nn'\ell}$. A symmetric upper-triangle storage convention
requires $\sqrt2$ weights on off-diagonal entries to retain the full
Frobenius inner product.

SOAP is a descriptor and kernel construction, not a unique neural architecture.
Regression predicts scalar energy and gradient forces.
An equivariant extension can retain $c_{i,n\ell}$ and read out
$\sum_n\alpha_n(p_i)\mathcal B_\ell(c_{i,n\ell})$; the power spectrum alone
has discarded the global orientation. Increasing angular bandwidth does not
remove all ambiguities at fixed correlation order
\citep{pozdnyakov2020}. Normalized kernels require positive self-overlap and
an explicit empty-neighborhood convention.

\subsection{EGNN: invariant messages and affine coordinates}

An $\EE(n)$-equivariant graph neural network (EGNN) stores scalar features
and coordinates $x_i\in\R^n$ \citep{satorras2021}.
The minimal construction has one coordinate per node, rather than $C$
independent vector channels:
\begin{align}
 m_{ij}&=\phi_e(h_i,h_j,\norm{x_i-x_j}^2,a_{ij}),\\
 x'_i&=x_i+\kappa_i\sum_j(x_i-x_j)\phi_x(m_{ij}),\label{eq:egnn}\\
 h'_i&=\phi_h(h_i,\sum_jm_{ij}),
\end{align}
where $\kappa_i$ is invariant. The sign difference from
$r_{ij}=x_j-x_i$ can be absorbed into $\phi_x$.
Messages are invariant and the relative-vector increment transforms linearly,
proving affine coordinate equivariance without a local frame.

Coordinate differences across layers are displacements; pooled node features
give invariant graph outputs. A conservative-force extension differentiates
an invariant final energy with respect to the original coordinates, including
all intermediate coordinate updates. The update in \eqref{eq:egnn} is not
inherently a force law.
The construction extends to arbitrary $n$. It retains all coordinates but has
no independently stored higher-degree features in its original layer.
Reflection-invariant scalar messages cannot distinguish mirror chirality.
If opposite edge coefficients differ, pair increments need not cancel;
equivariance alone does not impose conservation of center of mass, momentum,
or energy.

\subsection{PaiNN: persistent scalar and vector channels}

\model{PaiNN} stores $s_i\in\R^C$ and polar vectors $v_{i,c}\in\R^3$,
initialized by type embeddings and zero vectors \citep{schutt2021}.
Its edge interaction is structurally
\begin{align}
 \Delta s_i^{\rm msg}&=\sum_j a_s(s_j,d_{ij}),\\
 \Delta v_{i,c}^{\rm msg}
  &=\sum_j\big[
    a_{vv,c}(s_j,d_{ij})v_{j,c}
    +a_{vs,c}(s_j,d_{ij})u_{ij}\big].
\end{align}
The coefficients factor into node transformations and radial filters.
After these residual updates, channel maps produce
$u_{i,c}=\sum_bU_{cb}v_{i,b}$ and
$w_{i,c}=\sum_bV_{cb}v_{i,b}$.
Let $\eta_{i,c}=\norm{w_{i,c}}$ and
$\xi_{i,c}=u_{i,c}^\top w_{i,c}$. The local update is
\begin{equation}
 \Delta s_i=a_{ss}(s_i,\eta_i)+a_{sv}(s_i,\eta_i)\odot\xi_i,\qquad
 \Delta v_{i,c}=a_{vv,c}(s_i,\eta_i)u_{i,c}.
\end{equation}
Channel maps commute with spatial rotations; norms and inner products are
invariant. Thus true scalar/polar-vector inputs give an $\OO(3)$ construction.

Besides energy and gradient forces, the original work constructs tensorial
heads. For a translation-covariant reference point,
$\bar x_i=x_i-x_{\rm ref}$, examples are
\begin{equation}
 \mu=\sum_i(\mu_i+q_i\bar x_i),\qquad
 \alpha=\sum_i(\alpha_{0,i}\Id+
                \nu_i\bar x_i^\top+\bar x_i\nu_i^\top),
\end{equation}
where $\mu_i,\nu_i$ are vector heads and $q_i,\alpha_{0,i}$ scalar heads.
A charged system's electric dipole relative to a fixed laboratory origin
changes by total charge times translation; that target is different from a
dipole relative to a moving reference.
Vector-factorized higher-rank heads are possible, with capacity limited by
their factorization.
PaiNN concentrates channel mixing at nodes and feeds directional information
back to scalars through inner products. Its hidden state still contains only
$\ell=0,1$. Outer-product readout does not supply independent higher-degree
states to every intermediate layer. Cancellation of specific vector summaries,
cutoff smoothness, and energy-derivative cost remain relevant.

\subsection{Geometric vector perceptrons}

A geometric vector perceptron (GVP) maps scalar and vector channels
\citep{jing2021}. In row storage,
$(s,V)\in\R^n\oplus\R^{\nu\times3}$ transforms as $(s,VQ^\top)$.
The original norm-gated module is
\begin{align}
 V_h&=W_hV,\quad V_\mu=W_\mu V_h,\quad
 r_h=(\norm{(V_h)_a})_a,\quad r_\mu=(\norm{(V_\mu)_b})_b,\\
 s'&=\sigma(W_s[s;r_h]+b_s),\qquad
 V'=\diag(\sigma^+(r_\mu))V_\mu .
\end{align}
Vector matrices act on channels, and gates depend on invariant norms.
Scalar-conditioned vector gating in later software is a distinct variant.
Vector dropout removes whole channels, and normalization uses invariant scales.
Stochastic equivariance comparisons require matched random masks.

Original protein tasks predict invariant quality scores or amino-acid
probabilities. A compatible vector extension is $(w^\top V)^\top$;
a tensor extension is $V^\top A(s)V$, symmetric for $A=A^\top$.
These are extensions rather than original task heads.
The block's orthogonal symmetry assumes scalar/polar-vector inputs; signed
dihedrals and cross-product preprocessing need separate parity checks.
Output vectors remain in the span of input vector channels.
Domain-qualified approximation results do not imply universality for every
fixed graph network.

\subsection{Vector Neurons}

\model{Vector Neurons} build vector versions of linear maps, activations,
pooling, and invariant readout \citep{deng2021}.
For learned vector combinations $q$ and $k$,
\begin{equation}
 \operatorname{VNReLU}(q,k)=
 \begin{cases}
 q,&q^\top k\geq0,\\
 q-\dfrac{q^\top k}{\norm k^2}k,&q^\top k<0 ,
 \end{cases}\qquad k\ne0.
\end{equation}
The invariant branch condition and scale establish equivariance.
A zero-direction convention is necessary. Adding a constant positive
denominator regularizer preserves equivariance but changes the projection.
Invariant-score pooling must select entire vectors; ties require a
permutation-compatible rule such as averaging tied entries.

Reference vectors can form $F(RX)=RF(X)$ so that $F^\top v$ is invariant.
Reconstruction by $Fu$ requires an orthogonal frame; for general invertible
$F$, reconstruction is $F^{-\top}u$, and at rank deficiency is not unique.
Classification does not require inversion, whereas a reversible coordinate
interpretation does.
The inner-product and linear-combination modules commute with reflections;
cross-product frame modules need separate parity treatment.
Zero directions, rank-deficient references, and nonsmooth pooling become
particularly consequential for models requiring coordinate derivatives.

\subsection{Directional edge states: DimeNet and GemNet}

\model{DimeNet} attaches scalar arrays $m_{j\to i}$ to directed edges
\citep{klicpera2020}. Their values are invariant; direction is carried by
edges and invariant relative angles. With
\begin{equation}
 \cos\theta_{kji}=
 \frac{(x_k-x_j)^\top(x_i-x_j)}{d_{jk}d_{ji}},
\end{equation}
radial Bessel features and angular features proportional to
$j_\ell(z_{\ell n}d/r_c)P_\ell(\cos\theta)$ enter triplet interactions:
\begin{equation}
 m'_{j\to i}
 =\Phi\left(m_{j\to i},
       \sum_{\substack{k\in\cN(j)\\k\ne i}}
       \mathcal K(d_{kj},d_{ji},\cos\theta_{kji})m_{k\to j}\right).
\end{equation}
The kernel includes basis projection and bilinear channel mixing.
Its angular index is a frequency, not a nontrivial irrep action on edge
channels. Scalar contributions give energy and gradient forces.
Triplet counts can grow as $N\bar d^2$ with degree $\bar d$ even though
hidden arrays are scalar. Finite angular resolution, local aggregation,
cutoffs, and near-collinear derivatives remain limitations.

\model{GemNet} relates continuous spherical states to neighbor-direction
samples \citep{gasteiger2021}. With our convention
$u_{ac}=(x_c-x_a)/d_{ac}$, if $m_{c\to a}=f_a^X(u_{ac})$, then
$f_a^{RX}(Ru)=f_a^X(u)$ makes the moving sample values invariant.
Two-hop interactions use four-site geometry:
\begin{equation}
 \Delta m_{c\to a}
 =\sum_{(b,d)\in\mathcal Q_{ca}}
 \mathcal K(d_{ac},d_{ab},d_{bd},
              \phi_{cab},\phi_{abd},\theta_{cabd})m_{d\to b}.
\end{equation}
The expression abbreviates basis projections, alongside triplet paths and
residual blocks. GemNet-T and GemNet-Q have different path choices.
Reflection behavior depends on unsigned or signed torsions and their
subsequent basis treatment.

The original work includes both gradient forces and direct forces
$\sum_c\beta(m_{c\to a},d_{ac})u_{ac}$.
Both can be equivariant; only the gradient form is conservative by construction.
Finite moving samples do not uniquely determine an arbitrary spherical
function without reconstruction assumptions. Continuous approximation,
sampling, and fixed-network capacity are separate claims.
Four-site paths have potentially large combinatorial costs, motivating
contractions that avoid materializing every intermediate array.

\section{Irreducible and Cartesian tensor networks}\label{sec:tensors}

Higher-degree features provide explicit carriers for angular information.
Spherical coefficients and Cartesian STF tensors are equivalent realizations;
full Cartesian arrays are generally reducible. The representation identifies
how features transform, while coupling paths identify how they interact.

\subsection{Tensor Field Networks: steerable point convolutions}

Tensor Field Networks (TFNs) apply equivariant kernels to point features
\citep{thomas2018}. For input degree $\ell_1$ and output degree $\ell_3$,
\eqref{eq:kernel-constraint} is solved, away from $r=0$, by harmonic and
CG kernel bases:
\begin{equation}\label{eq:tfn-kernel}
 K_{cm_3,am_1}^{\ell_3\ell_1}(r)
 =\sum_{\ell_2,m_2}
 w_{ca}^{\ell_1\ell_2\ell_3}(\norm r)
 C^{\ell_3m_3}_{\ell_1m_1,\ell_2m_2}
 y_{\ell_2m_2}(\hat r).
\end{equation}
The convolution is \eqref{eq:unified-message}, with triangle-admissible
paths. A parity-aware extension requires $p_3=p_1(-1)^{\ell_2}$;
rotation/translation equivariance alone does not assert reflection behavior.
Self-interaction mixes copies of the same irrep, while norm nonlinearities
preserve their actions.

The CG identity, invariant radial weights, and shared summation give the
equivariance proof. Task heads select scalar, vector, or STF output blocks,
followed by \eqref{eq:stf-readout}; positions additionally require an anchor.
TFN is consequently a layer family rather than a single physical predictor.
Bandwidth, multiplicities, edges, and path choices determine cost.
Directional kernels at collisions need exclusion, a solid-harmonic
extension, or a separately defined zero-displacement map. A fixed bandwidth
and receptive field do not automatically establish universality.

\subsection{e3nn: parameterizing operator spaces}

\model{e3nn} is a composable operator framework, not a single architecture
\citep{geiger2022}. Its tensor products coordinate
$\Hom_G(\cH_1\otimes\cH_2,\cH_3)$ through CG paths and multiplicities,
as in \eqref{eq:general-bilinear}. Common interfaces differ mathematically
\citep{e3nntensor}:
\begin{itemize}
 \item A fully connected tensor product learns admissible multiplicity
 connections and contracts them into specified output channels.
 \item A full tensor product retains separate output copies for admissible
 input pairs and paths, without that learned contraction.
 \item An elementwise product restricts channel pairings, remaining
 equivariant within a smaller operator family.
\end{itemize}
The first two can have different output dimensions and should not be
timed as interchangeable computational tasks.

Invariantly conditioned weights preserve equivariance, as in radial
convolutions \citep{e3nnconv}. Weight sharing, normalization, and connection
modes affect parameter freedom and numerical scales.
Tensor squaring can exploit exchange symmetry: an antisymmetric path vanishes
for the same vector twice, but not necessarily between distinct channels.
The decomposition $1_-\otimes1_-=0_+\oplus1_+\oplus2_+$ is explicit in
\cref{app:vector-product}.
Type-aware interfaces do not repair incorrectly labeled parity, a
non-equivariant neighbor rule, or a mismatched physical readout.
A complete bilinear operator family also does not, without further
assumptions, make a fixed finite network universal.

\begin{figure}[tb]
 \centering
 \includegraphics[width=\linewidth]{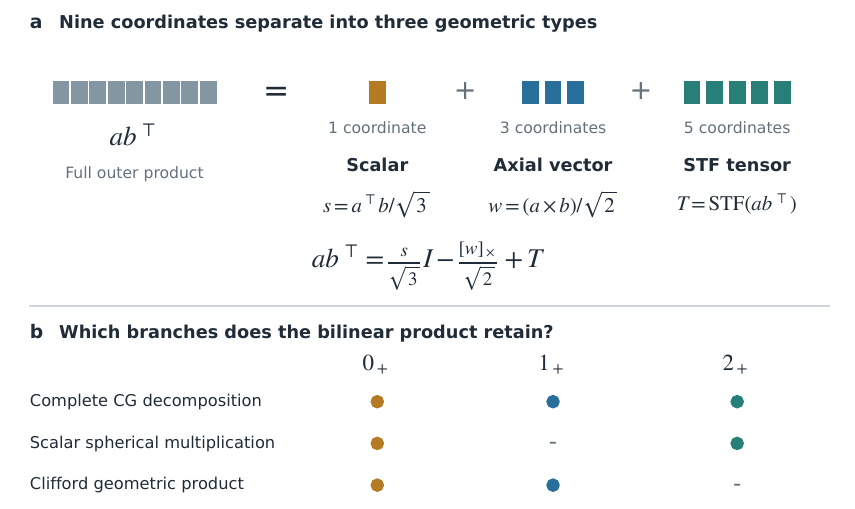}
 \caption{Two polar vectors yield $1+3+5$ independent scalar, axial-vector,
 and STF coordinates. Tiles count independent coordinates in the respective
 normalized bases; they are not entries of Cartesian matrices.
 Counts describe the ambient tensor-product space; a single outer product
 lies in its rank-one subset.
 The orthogonal decomposition in \cref{app:vector-product} reconstructs
 all nine coordinates of $ab^\top$. Filled circles denote retained
 branches and dashes denote absent branches for the displayed bilinear
 operation on two vectors. Scalar spherical multiplication omits the axial
 branch; the $\operatorname{Cl}_3$ geometric product omits the STF branch.
 This is an operator comparison, not a claim about arbitrary deep
 compositions.}
 \label{fig:vector-product}
\end{figure}

\subsection{SE(3)-Transformer: attention with equivariant values}

The SE(3)-Transformer combines irrep features with steerable key and value
kernels \citep{fuchs2020}. Queries are obtained by self-interaction; a
matched-type contraction gives
\begin{equation}
 s_{ij}=\sum_\ell\ip{q_i^\ell}{k_{ij}^\ell},\quad
 \alpha_{ij}=\operatorname{softmax}_j(s_{ij}),\quad
 h_i'=\mathcal S(h_i)+\sum_j\alpha_{ij}v_{ij}.
\end{equation}
Scores are invariant, value kernels obey \eqref{eq:kernel-constraint},
and $\mathcal S$ is an intertwiner. For $\OO(3)$, query/key parities and
kernel paths must also match. Selecting an output block and a fixed
Cartesian conversion supplies the task head.
Attention does not determine the target type or ensure conservative forces.
It adds content dependence without interpreting geometric coordinates as
unrelated tokens, while still paying for keys, queries, values, and retained
tensor-product paths.

\subsection{NequIP: an energy-centered tensor architecture}

\model{NequIP} combines radial functions, harmonic edge embeddings, tensor
products, self-interaction, and gates in a local potential
\citep{batzner2022}. Suppressing detailed layer ordering, its geometry is
\begin{equation}
 h_i^{t+1}=\operatorname{Gate}\left(
 \mathcal S_th_i^t+
 \sum_j\operatorname{TP}_{W_t(d_{ij})}
                       (h_j^t,y(u_{ij}))\right).
\end{equation}
Each constituent is equivariant under its declared types.
An atom-wise scalar head gives
\begin{equation}
 E(X,z)=\sum_i\varepsilon_{z_i}(h_i^{T,0,+}),\qquad
 F_i=-\nabla_{x_i}E .
\end{equation}
Thus smooth force predictions inherit \cref{prop:forces}.
The architecture organizes general tensor machinery around a physical
energy task. Its cutoff and depth limit the receptive field, and force
training includes coordinate derivatives.
Neither a tensor-product microbenchmark nor an energy-only forward time
is the complete cost of the force model. Quantitative accuracy advantages
require dataset- and configuration-specific evidence.

\subsection{ACE: correlation order as an independent axis}

The atomic cluster expansion (ACE) starts from local density projections
\citep{drautz2019,drautz2020},
\begin{equation}
 A_{i,a\ell m}=\sum_jR_{a\ell}(d_{ij},z_j)y_{\ell m}(u_{ij}),
\end{equation}
and forms coupled products,
\begin{equation}\label{eq:ace}
 B^{JM}_{i,\mathbf a,\boldsymbol\ell,\lambda}
 =\sum_{m_1,\ldots,m_\nu}
 \mathcal C^{JM,\lambda}_{\boldsymbol\ell,\mathbf m}
 \prod_{s=1}^{\nu}A_{i,a_s\ell_sm_s}.
\end{equation}
The label $\lambda$ resolves coupling multiplicities in repeated products.
The generalized CG tensor intertwines the product action with $V_J$.
Output parity is the product of input parities when reflections are tracked.
Scalar energies select $J=0$; tensorial expansions retain other $J$ and
use STF readout.

Expanding the product of $\nu$ neighbor sums gives terms involving at most
$\nu$ distinct neighbors plus the center. Repeated-neighbor terms have
lower body order. The density trick computes the sums before multiplying,
avoiding explicit neighbor-tuple enumeration. For a fixed basis budget,
neighbor accumulation is linear in neighbor count, but basis size can grow
rapidly with radial, chemical, angular, and correlation resolutions.

Bandwidth $L$ and correlation order $\nu$ are independent. A scalar can be
obtained by coupling several nonzero degrees; a high-bandwidth density can
still be contracted only quadratically.
Completeness and stability require the domains and limiting conditions
stated in the corresponding theory \citep{dusson2022}.
A nonlinear MLP on a finite ACE basis changes its strictly finite-polynomial
body-order interpretation. Polynomial conditioning, basis selection, and
locality remain constraints.

\subsection{MACE: many-body products within message passing}

\model{MACE} inserts ACE-like products into learned equivariant updates
\citep{batatia2022}. First, convolution gives pooled one-particle features,
\begin{equation}
 A_i^{t,\ell,p}
 =\sum_{j,\ell',p',k}
 W_t^{\ell'p',k;\ell p}(d_{ij})
 [h_j^{t,\ell',p'}\otimes_{\cg}y_k(u_{ij})]_\ell .
\end{equation}
Symmetrized products are coupled as in \eqref{eq:ace}. Type-dependent
weights contract paths and correlation orders:
\begin{equation}
 m_i^{t,J,p}=\sum_{\nu,\mathbf a,\lambda}
 W^{t,z_i,J,p}_{\nu,\mathbf a,\lambda}
 B_i^{t,J,p;\nu,\mathbf a,\lambda},\qquad
 h_i^{t+1}=\mathcal U_tm_i^t+\mathcal S_{t,z_i}h_i^t .
\end{equation}
These equations describe the coupling structure; implementations use
specified channel connections and sharing.
Generalized CG identities, same-type maps, and residual composition prove
equivariance.

For type-scalar first-layer inputs, a $\nu$-factor product has at most
$(\nu+1)$-body dependence. Later features already depend on environments,
so this count alone no longer bounds the multilayer model's effective
body order. $J$, $\nu$, and depth must be recorded separately.
The original potential sums scalar contributions across layers and
differentiates its energy. A direct tensor-property head is a compatible
extension. Pooling before products reduces neighbor-tuple enumeration,
but high-order contractions, derivatives, and basis sizes still incur
cost. Fewer layers need not imply lower end-to-end latency.

\subsection{Full Cartesian tensor constructions}

One can instead compute in
\begin{equation}
 \mathcal T=\bigoplus_{k=0}^{k_{\max}}
       \R^{C_k}\otimes(\R^3)^{\otimes k},\qquad
 T\mapsto Q^{\otimes k}T .
\end{equation}
Tensor products, index permutations, and Kronecker contractions are
equivariant: contracted orthogonal factors cancel.
Invariant scalar weights preserve the property.
Levi--Civita contractions need determinant factors under reflections.
For example,
\begin{equation}
 T_i'=a_iT_i+b_i\tr(T_i)\Id+\sum_jc_{ij}r_{ij}r_{ij}^\top,\qquad
 v_i'=\alpha_iv_i+\sum_j\beta_{ij}T_jr_{ij}
\end{equation}
are valid for invariant coefficients and compatible tensor types.
Cartesian rank $k$ is not angular degree: rank two contains degrees
zero, one, and two. Full storage costs $3^k$ coordinates per channel;
rank-$k$ STF storage has $2k+1$ independent coordinates.
Low-rank physical outputs are direct, but arbitrary entrywise nonlinearities
or matrix functions are not automatically admissible.

\subsection{Irreducible Cartesian tensor products and ICTP}

STF tensors realize individual irreps in Cartesian coordinates
\citep{zaverkin2024}. For $\ell\geq2$,
\begin{equation}
 \dim\Sym^\ell_0(\R^3)
   =\binom{\ell+2}{2}-\binom{\ell}{2}=2\ell+1 .
\end{equation}
Arbitrary parity is realized by a determinant twist,
\begin{equation}
 \tau_{\ell,p}(Q)T=(\det Q)^\kappa Q^{\otimes\ell}T,\qquad
 \kappa=\frac{1-p(-1)^\ell}{2}.
\end{equation}
For STF inputs $A,B$ of ranks $\ell_1,\ell_2$, degree-$J$ coupling takes
two forms. If $\ell_1+\ell_2-J=2k$, contract $k$ cross-input pairs and
apply STF projection $\Pi_J$:
\begin{equation}
 \mathcal C_J(A,B)=a_{\ell_1\ell_2J}
             \Pi_J\operatorname{contr}_k(A\otimes B).
\end{equation}
If $\ell_1+\ell_2-J=2k+1$, use one additional Levi--Civita contraction:
\begin{equation}
 \mathcal C_J(A,B)=b_{\ell_1\ell_2J}
             \Pi_J\operatorname{contr}_{k,\epsilon}(A\otimes B).
\end{equation}
Constants depend on normalization. These are coordinates for the CG
intertwiners; invariance of $\delta$, the determinant law of $\epsilon$,
and commutation of STF projection with orthogonal action prove equivariance.

ICTP uses these products in many-body message passing. Its original
potential reads scalar energy and gradient forces; direct STF-property
heads are compatible extensions. Exactly equivalent Cartesian and
spherical bases have identical expressivity. Low-rank contraction can
be convenient for hardware, while full high-rank storage and trace removal
can be expensive. Not storing CG tables explicitly does not remove CG
selection rules.

\subsection{TensorNet: matrix storage with mixed parity}

\model{TensorNet} stores $3\times3$ matrices carrying
$0_+\oplus1_-\oplus2_+$ \citep{simeon2023}. Let
\begin{equation}
 P_0X=\frac{\tr X}{3}\Id,\quad
 P_1X=\frac{X-X^\top}{2},\quad
 P_2X=\frac{X+X^\top}{2}-P_0X .
\end{equation}
The antisymmetric part encodes a polar vector.
The paper's displayed embedding uses $A(v)=-[v]_\times$ relative to the
cross-matrix convention of \cref{app:vector-product}; this fixed phase
changes the coordinate identification, not the parity action.
For $Q=(-\Id)^\epsilon R$ the action is
\begin{equation}\label{eq:tensornet-action}
 \tau(Q)X=
 \begin{cases}
 RXR^\top,&\epsilon=0,\\
 RX^\top R^\top,&\epsilon=1.
 \end{cases}
\end{equation}
Inversion changes the antisymmetric block's sign.
This is not the action of an ordinary second-rank polar tensor, whose
antisymmetric component is axial.

Distance/type-dependent coefficients embed edges using
$\Id$, $[u_{ij}]_\times$, and
$u_{ij}u_{ij}^\top-\Id/3$.
Blockwise channel maps, Frobenius normalization, and summation generate
$Y_i,M_i$. A key interaction is $J_i=Y_iM_i+M_iY_i$.
Symmetrization respects the reflection action because
\begin{equation}
 J(X^\top,Y^\top)=J(X,Y)^\top,\qquad
 [X^\top,Y^\top]=-[X,Y]^\top .
\end{equation}
An unrestricted ordered product does not have the required transpose law.
Squaring a single matrix does, so residual polynomials such as
$X'=X+Z+Z^2$ are compatible with the same type.

The potential reads invariant block norms and differentiates energy.
The original work also constructs dipole and symmetric-tensor heads.
To read a general ordinary second-rank tensor, the odd-parity
antisymmetric feature needs conversion: two polar-vector antisymmetric
blocks can form an even-parity block
$A_+=\tfrac12(A_1A_2-(A_1A_2)^\top)$,
which combines with scalar and STF outputs.
The original nuclear-shielding head uses this even-parity antisymmetric
construction; its dipole and polarizability heads use the vector block
and the scalar-plus-STF blocks, respectively \citep[Appendix A.3]{simeon2023}.
Array shape alone thus does not identify physical tensor type.
The restricted low-degree matrix interactions also differ from a general
arbitrary-bandwidth CG layer.

\section{Group convolutions and gauge-equivariant fields}\label{sec:groups}

Direction can be a function argument rather than a finite tensor index.
Group convolution follows this choice explicitly; steerable kernels express
the same symmetry through a fiber representation. Their relationships follow
from harmonic analysis, while their truncated state sizes and numerical
realizations can differ substantially \citep{poulenard2022}.

\subsection{Finite orientation groups and regular representations}

Let a finite group $H\subset\OO(d)$ preserve a lattice $\Lambda$.
The spatial symmetry group is $G=\Lambda\rtimes H$ with
$(t,h)(s,k)=(t+hs,hk)$.
An image transforms by
$[L_{(t,h)}f](x)=f(h^{-1}(x-t))$.
Group-equivariant CNNs lift it to a function on $G$
\citep{cohen2016}:
\begin{align}
 F_b(t,h)&=\sum_{x,c}\psi_{bc}(h^{-1}(x-t))f_c(x),\\
 [\mathcal KF]_b(g)&=\sum_{u,c}K_{bc}(g^{-1}u)F_c(u).
\end{align}
The feature space is $\R^C\otimes\ell^2(G)$ and its sampled basis is
$e_c\otimes\delta_g$. Orientation indices transform by permutation;
they are not independent ordinary channels.
Substitution $u=av$ proves
$\mathcal K L_aF=L_a\mathcal KF$.
Shared pointwise activations commute with this permutation action.
Biases, pooling, boundary rules, and striding must be compatible with the
claimed symmetry. Square lattices support exact $C_4$ or $D_4$ actions;
general continuous-angle rotations require a separate interpolation analysis.

Orientation summation gives invariant scalar fibers. A compatible
representation-valued extension is
\begin{equation}\label{eq:finite-readout}
 z(x)=\frac1{|H|}\sum_{h\in H}\rho_{\rm out}(h)BF(x,h).
\end{equation}
Under $(t,k)$ this becomes
$\rho_{\rm out}(k)z(k^{-1}(x-t))$.
For $\rho_{\rm out}(h)=h$ it gives a $d$-dimensional Cartesian vector.
It is an explicit extension of the common classification pooling head.
Regular-representation features make nonlinearities simple, but their storage
grows with $|H|$ and dense orientation mixing adds cost. More discrete
orientations do not by themselves establish exact continuous equivariance.

\subsection{Planar steerable kernels}

For $G=\R^2\rtimes H$ with $H\subseteq\OO(2)$, a field
$f:\R^2\to V$ transforms by
$[T_{(t,h)}f](x)=\rho(h)f(h^{-1}(x-t))$.
Real $\SO(2)$ irreps are scalars and two-dimensional frequency-$m$ blocks
\begin{equation}
 \rho_m(R_\theta)=
 \begin{pmatrix}\cos m\theta&-\sin m\theta\\
                 \sin m\theta&\cos m\theta\end{pmatrix},\quad m\geq1.
\end{equation}
Reflection actions must additionally be specified for $\OO(2)$.
Steerable CNNs learn coefficients in a basis of kernels satisfying
\citep{weiler2019}
\begin{equation}
 [\mathcal Kf](x)=\int_{\R^2}K(r)f(x+r)\dd r,\qquad
 K(hr)=\rho_{\rm out}(h)K(r)\rho_{\rm in}(h)^{-1}.
\end{equation}
In an auxiliary complex-frequency convention, a frequency-$m$ to
frequency-$n$ block has angular form
$K_{nm}(s,\phi)=a_{nm}(s)e^{\mathrm i(n-m)\phi}$.
Real bases, reflections, and finite subgroups modify the coordinate form
and constraints; radial basis choice remains an implementation decision.
At $r=0$, nonzero angular-frequency kernels require compatible vanishing
or regularity.

Substitution $r=hs$ proves the continuous convolution identity.
Nonlinearities must respect each fiber type, for example radial gates on
two-dimensional frequency blocks. Frequency one gives a planar vector
after a fixed intertwiner; frequency two gives the planar STF tensor
$\frac1{\sqrt2}\left(\begin{smallmatrix}a&b\\b&-a\end{smallmatrix}\right)$.
Trace and antisymmetric components require their own types.
Frequency truncation controls angular capacity; spatial grid sampling and
interpolation separately determine numerical equivariance.

\subsection{Spherical signals and rotation-group signals}

Spherical CNNs lift a function on $S^2$ to a function on $\SO(3)$ so
that a filter can retain its orientation about its own axis
\citep{cohen2018}:
\begin{align}
 [\mathcal C_\psi f](R)&=\int_{S^2}\psi(R^{-1}u)^\top f(u)\dd\Omega(u),\\
 [\mathcal C_\Psi F](R)&=\int_{\SO(3)}\Psi(R^{-1}S)^\top F(S)\dd S .
\end{align}
The scalar inner products displayed define one output channel; matrix-valued
filters give multiple output channels.
The actions are $L_Qf(u)=f(Q^{-1}u)$ and
$L_QF(R)=F(Q^{-1}R)$. Invariance of the measures proves equivariance.
The sphere has one $V_\ell$ per degree, while the group has $2\ell+1$
copies. Under normalized Haar measure, one real Fourier convention is
\begin{equation}
 \widehat F^\ell=\int F(R)D^\ell(R)\dd R,\qquad
 F(R)=\sum_\ell(2\ell+1)\tr((\widehat F^\ell)^\top D^\ell(R)).
\end{equation}
Left rotation sends $\widehat F^\ell$ to $D^\ell(Q)\widehat F^\ell$.
Bandlimited state sizes are $O(L^2)$ on $S^2$ and $O(L^3)$ on $\SO(3)$.

Pointwise function nonlinearities commute with exact pullback, and exact
spectral projection commutes with rotations. Evaluating this composition
on a finite grid introduces quadrature and aliasing questions.
Spherical moments \eqref{eq:integral-readout}, or group moments
$\int Ra\,F(R)\dd R$, supply compatible vector extensions.
Invariant pooling supplies classification heads. The group lifting incurs an
additional angular dimension; radial information and point-cloud translations
must still be specified when applying these constructions to Euclidean data.

\subsection{LieConv: convolution through relative group coordinates}

If a Lie group acts transitively on $M$, choose a reference point $o$ and
stabilizer $H$. A point represents the entire coset
$\operatorname{Lift}(x)=s(x)H$, not a unique group element.
Nontransitive actions need an orbit label $\eta\in M/G$; rotations of
$\R^3$, for example, cannot change radius.
\model{LieConv} parameterizes kernels in Lie-algebra coordinates
\citep{finzi2020},
\begin{equation}
 \log(g^{-1}u)=\sum_a\xi_a(g^{-1}u)A_a,\qquad
 K_\theta(g^{-1}u;\eta,\eta')=
       \operatorname{MLP}_\theta(\xi(g^{-1}u),\eta,\eta').
\end{equation}
The $A_a$ form a basis of the Lie algebra, not of spherical harmonics.
Surjectivity of the exponential map in the intended group class does not
make a logarithm globally unique or continuous.

With left Haar measure,
$[\mathcal Kf](g)=\int_G K_\theta(g^{-1}u)f(u)\dd u$.
Left multiplication preserves the relative group element:
$(ag)^{-1}(au)=g^{-1}u$; measure invariance proves equivariance.
A discrete version sums $\omega_jK(g_i^{-1}g_j;\eta_i,\eta_j)f_j$ over
left-compatible neighborhoods. Coupled lifted samples retain the identity
sample by sample. Independently resampled stabilizer elements generally
give a distributional or expectation statement instead.

Stabilizer averaging returns scalar fields on $M$.
Representation-weighted averages give vector/tensor extensions, while an
invariant energy or Hamiltonian gives derivative-based dynamics, as in the
original applications. Nonfree actions create lifting overhead, nontransitive
ones require orbit information, and noncompact integrations need
integrability assumptions. Arbitrary MLPs act on scalar channels of group
functions; this does not justify applying them directly to vector fibers.

\subsection{LieTransformer: content-dependent interactions on a group}

\model{LieTransformer} uses the same lifting principle but makes
interactions depend on both content and relative group position
\citep{hutchinson2021}. One admissible score is
\begin{align}
 e_f(g,u)&=\frac{q(g)^\top k(u)}{\sqrt d}\,
 b_\theta(\xi(g^{-1}u)),\\
 \alpha_f(g,u)&=
 \frac{e^{e_f(g,u)}}{\int_{\cN(g)}e^{e_f(g,w)}\dd w},\qquad
 f^+(g)=\int_{\cN(g)}\alpha_f(g,u)v(u)\dd u .
\end{align}
The paper permits more general combinations of content and position kernels;
the displayed score is an illustrative admissible instance.
Under simultaneous left multiplication, content values and relative positions
are unchanged, proving the score and normalized-weight identities.
Changing variables in the value integral completes the proof.
For nonuniform discrete samples, numerator and denominator need consistent
measure weights.

In $\SE(3)$ coordinates $(x,R)$, a compatible vector readout is
$v(x)=\int RBF(x,R)\dd R$; scalar stabilizer averaging or Hamiltonian
readout is a different task choice. Dense attention is quadratic in the
number of lifted tokens; stabilizer sampling can enlarge this number
substantially. Local attention trades cost against receptive range.
The finite-sampling qualifications of LieConv apply as well.

\subsection{Gauge-equivariant fields and transport}

Global rotation changes a configuration; a gauge change replaces the
coordinate frame used to describe the same geometric object.
On an oriented Riemannian $d$-manifold, let $F_p:\R^d\to T_pM$ be a
local orthonormal frame. A feature of fiber type $\rho$ is a section of
the associated bundle $FM\times_\rho V$; it need not admit a global
vector-valued trivialization. Under $F_p'=F_pk_p$,
$f_{F'}(p)=\rho(k_p^{-1})f_F(p)$.
Gauge CNNs enforce compatibility with independent frame changes
\citep{cohen2019}.

In a normal neighborhood with a chosen short geodesic and connection, define
\begin{equation}
 v_{pq}=F_p^{-1}\log_pq,\qquad
 G_{p\leftarrow q}=F_p^{-1}\mathcal P_{p\leftarrow q}F_q .
\end{equation}
They transform as
$v'_{pq}=k_p^{-1}v_{pq}$ and
$G'_{p\leftarrow q}=k_p^{-1}G_{p\leftarrow q}k_q$.
A kernel satisfying
$K(k^{-1}v)=\rho_{\rm out}(k^{-1})K(v)\rho_{\rm in}(k)$ gives
\begin{equation}
 f^+(p)=\int_{\cN(p)}
 K(v_{pq})\rho_{\rm in}(G_{p\leftarrow q})f(q)\dd\operatorname{vol}(q).
\end{equation}
The $k_q$ factors cancel between transported features and input coordinates;
the remaining $k_p^{-1}$ factors out as the output action.
Using tangent-space Lebesgue integration instead requires the exponential
map's volume Jacobian. Cut loci, path ambiguity, discrete area weights,
and connection estimates belong to the implementation.

For an embedded surface, a tangent vector reads out as
$v_{\rm ambient}=d\iota_pF_pz$; with a stored $3\times2$ tangent basis it
is simply $F_pz$, and a tangent matrix becomes $F_pAF_p^\top$.
These heads do not cover arbitrary normal components.
On an abstract manifold the natural output is the section itself.
Gauge equivariance removes coordinate-choice dependence; global-isometry
equivariance additionally needs compatible geometry and parameter sharing.
It does not imply invariance under arbitrary deformations.

\section{Local frames, canonicalization, and symmetrization}\label{sec:frames}

Frame methods move symmetry constraints from repeated hidden layers to
coordinate selection and output reconstruction. This can enable ordinary
backbones, but it creates a geometric obligation: the selected coordinates
must be well defined and compatible with the group, including at symmetric
and nearly degenerate inputs.

\subsection{Complete local frames and scalarization}

Let $a(X),b(X)$ be equivariant, noncollinear vectors. On
$a\ne0$ and $a\times b\ne0$, Gram--Schmidt gives
\begin{equation}\label{eq:local-frame}
 e_1=\frac{a}{\norm a},\quad
 e_2=\frac{b-(e_1^\top b)e_1}{\norm{b-(e_1^\top b)e_1}},\quad
 e_3=e_1\times e_2,\quad F=(e_1,e_2,e_3).
\end{equation}
For $R\in\SO(3)$, $F(RX)=RF(X)$. Hence $F^\top v$,
$F^\top TF$, and $(F^\top)^{\otimes k}T$ are invariant local coordinates.
Retaining all these coordinates is a complete change of basis, rather than
a compression. A generic rank-$k$ tensor still has $3^k$ raw entries.

\model{ClofNet} uses edge-level complete local frames, scalarization,
ordinary graph updates, and vectorization \citep{du2022}.
Its particular frame uses centered positions, an edge difference, and cross
products; \eqref{eq:local-frame} describes the mechanism through a different
explicit frame. Once the inputs to a scalar message $\phi_m$ have all been
converted in a compatible edge frame $F_{ij}$,
\begin{equation}
 m_{ij}=\phi_m(h_i,h_j,s_{ij},a_{ij}),\qquad
 v_i=\sum_jF_{ij}u(m_{ij}),\qquad
 T_i=\sum_jF_{ij}A(m_{ij})F_{ij}^\top
\end{equation}
give invariant messages and equivariant outputs.
Moving meaningful local components between frames requires
$F_i^\top F_j$ or the corresponding higher-rank action.

This approach permits arbitrary scalar nonlinearities within valid local
coordinates. The main limitations are the frame domain, selection rule, and
derivatives. At collinearity, vanishing vectors, or coincident eigenvalues,
a complete frame can fail to exist or vary continuously.
Adding an $\varepsilon$ to a normalization denominator does not replace a
missing axis or preserve exact orthonormality. Cross-product handedness also
requires parity treatment if reflections are included.
Coordinate outputs add a moving anchor; direct force outputs do not become
conservative by frame reconstruction alone. Differentiating a scalar energy
must include derivatives through the frame.

\subsection{Single canonicalization and residual symmetry}

A canonicalizer chooses $c(X)\in G$ and forms $X_{\rm can}=c(X)^{-1}X$.
If $c(gX)=gc(X)$ on its domain, any backbone $\phi$ gives
\begin{equation}\label{eq:canonical}
 F(X)=\rho(c(X))\phi(c(X)^{-1}X).
\end{equation}
The canonical input is unchanged under $g$ and the output prefactor
supplies $\rho(g)$. If only
$c(gX)=gc(X)h$ for $h$ in a residual subgroup, the backbone must be
equivariant to that subgroup or its choices must be averaged.
An unrestricted local backbone does not resolve residual gauge.

There is an immediate obstruction at a nontrivial stabilizer. If $sX=X$,
strict canonicalizer equivariance would give $c(X)=sc(X)$, hence $s=e$.
A single complete group-valued canonicalizer cannot satisfy this condition
on all symmetric inputs. Continuity has additional topological obstructions,
including in settings where a measurable or discontinuous selection is
available \citep{dym2024}. The exact nonexistence domain matters; this is not
a claim that useful local canonicalizations never exist.

\begin{figure}[tb]
 \centering
 \includegraphics[width=\linewidth]{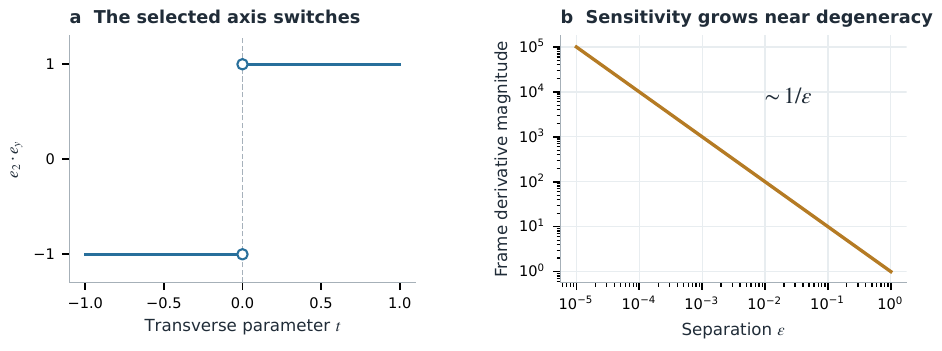}
 \caption{A frame can be equivariant on its nondegenerate domain while
 becoming unstable near its boundary. With $a=e_x$ and $b=(1,t,0)$,
 the second Gram--Schmidt axis changes sign at collinearity. For
 $b=(1,\epsilon,0)$, a transverse $z$ perturbation changes that axis
 with derivative magnitude $1/\epsilon$; the right curve evaluates a
 centered finite difference with step $10^{-5}\epsilon$.
 These are analytic examples, not learned-model performance measurements.}
 \label{fig:frame-degeneracy}
\end{figure}

\subsection{Finite frame averaging}

A finite frame is a nonempty finite subset
$\mathcal F(X)\subset G$ satisfying
$\mathcal F(gX)=g\mathcal F(X)$.
Frame averaging wraps an arbitrary backbone \citep{puny2022}:
\begin{equation}\label{eq:frame-average}
 [\mathcal A\phi](X)=\frac1{|\mathcal F(X)|}
   \sum_{F\in\mathcal F(X)}\rho(F)\phi(F^{-1}X).
\end{equation}
The substitution $F'=gF$ gives
$[\mathcal A\phi](gX)=\rho(g)[\mathcal A\phi](X)$.
If $\phi$ is already equivariant, every summand equals $\phi(X)$,
so the wrapper is a projection.

For a centered point cloud with invariant permutation-compatible weights,
the covariance $C(X)=\sum_iw_i\bar x_i\bar x_i^\top$ satisfies
$C(RX)=RC(X)R^\top$.
Distinct eigenvalues determine ordered axes up to sign. Enumerating all
signs gives eight $\OO(3)$ frames, or four right-handed $\SO(3)$ frames.
This construction is valid only where the distinct-eigenvalue assumption
holds. At a repeated eigenvalue, a continuous family of eigenspace
rotations is missing from a sign-only enumeration.

Vector and matrix readouts average $Fu(F^\top\bar X)$ and
$FA(F^\top\bar X)F^\top$, respectively.
Positions additionally restore the centroid. Node outputs still need a
permutation-compatible backbone; averaging rotations cannot remove
arbitrary dependence on node numbering.
A small frame set can reuse optimized ordinary predictors, at roughly one
backbone evaluation per frame. Exact algebraic equivariance does not itself
ensure continuity or differentiability of the wrapper.

\subsection{Measure-valued frames and continuity}

A more flexible construction associates a Borel probability measure
$\mu_X$ on a compact group with each input. Finite weighted frames are
$\mu_X=\sum_aw_a(X)\delta_{F_a(X)}$, $w_a\geq0$, $\sum_aw_a=1$.
If $\mu_{gX}=(L_g)_*\mu_X$, define
\begin{equation}\label{eq:measure-frame}
 [\mathcal A_\mu\phi](X)=
 \int_G\rho(F)\phi(F^{-1}X)\dd\mu_X(F).
\end{equation}
The pushforward identity proves equivariance by $F'=gF$.
For continuous actions and backbone, compactness of $G$ and weak continuity
of $X\mapsto\mu_X$ imply continuity of this average.
A local chart can disappear if its weight vanishes in a way that makes the
complete construction continuous; softmax weights alone do not prove it.

Strict measure equivariance at $X$ requires invariance under left
multiplication by $G_X$. At the zero input under all rotations, this
forces Haar measure, not a nonempty finite atomic measure.
Robust weighted-frame theory therefore uses a weaker stabilizer-aware
condition \citep{dym2024}. Write
\begin{equation}
 \langle\nu\rangle_X=\int_{s\in G_X}(L_s)_*\nu\dd s,\qquad
 \overline\mu_X=\langle\mu_X\rangle_X .
\end{equation}
Weak equivariance means
$\overline\mu_{gX}=(L_g)_*\overline\mu_X$.
The relevant continuity condition at a limiting input is
\begin{equation}\label{eq:robust-continuity}
 X_n\to X\quad\Longrightarrow\quad
       \langle\mu_{X_n}\rangle_X\rightharpoonup\overline\mu_X .
\end{equation}
The stabilizer on the left belongs to the \emph{limit} input, not to
$X_n$. This distinction matters when stabilizers change.

For scalar invariant outputs the normalized integrand is constant along
the relevant stabilizer orbits. For a general equivariant output,
weak equivariance needs a stable backbone, satisfying
$\rho(s)\phi(X)=\phi(X)$ for $s\in G_X$, or a corresponding stable
frame modification. Without this condition, an arbitrary vector bias at
a fully symmetric input already contradicts \cref{prop:stabilizer}.
Continuity guarantees also do not imply the differentiability needed for
force models. Random selection of one frame estimates an average and
generally loses the single-evaluation exact identity unless sampling is
coupled compatibly.

\subsection{Reynolds averaging as a reference construction}

For compact $G$ with normalized Haar measure, an arbitrary continuous
backbone can be projected onto equivariant maps:
\begin{equation}\label{eq:reynolds}
 [\mathcal R\phi](x)=
 \int_G\rho_{\rm out}(g^{-1})
           \phi(\rho_{\rm in}(g)x)\dd g .
\end{equation}
Right invariance and substitution $k=gh$ yield
$[\mathcal R\phi](\rho_{\rm in}(h)x)
=\rho_{\rm out}(h)[\mathcal R\phi](x)$.
The operator fixes equivariant maps and is idempotent.
Unlike adaptive frames, the measure is fixed over the whole group.

Finite groups permit exact uniform averaging. Haar Monte Carlo estimates
have the correct expectation and, under finite-variance assumptions,
root-mean-square error of order $M^{-1/2}$.
A fixed finite sample is generally not exactly equivariant to an entire
continuous group. Data augmentation during training is a different
operation and does not establish the output identity in \eqref{eq:reynolds}.
The full Euclidean group has noncompact translations and no normalized
Haar probability measure; one typically eliminates translations before
averaging the compact rotation group.
This construction is valuable as a proof device and reference, while
computational cost scales with the required group evaluations.

\section{Alternative algebraic and differential constructions}\label{sec:algebra}

Geometric algebra supplies a closed multiplication, general matrix-group
constraints supply intertwiner bases, and differential operators supply
geometric local maps on fields. Each route changes the computational language.
None removes the need to specify representations, nonlinearities, and output
types.

\subsection{Clifford algebras and equivariant geometric products}

For a quadratic vector space $(V,q)$, the Clifford algebra is
\begin{equation}
 \operatorname{Cl}(V,q)=T(V)/\langle v\otimes v-q(v)1\rangle.
\end{equation}
An orthogonal basis obeys $e_ie_j+e_je_i=2g_{ij}$.
Its blade basis $e_A$, indexed by subsets of $\{1,\ldots,d\}$, has
$2^d$ elements. Multivector channels decompose by grade,
$X_c=\sum_{k=0}^d\Pi_kX_c$.
Grade is exterior-algebra degree, not angular degree.

Every $q$-orthogonal map extends uniquely to an algebra automorphism
$\alpha_Q$, because it preserves the defining relations. Therefore
\begin{equation}
 \alpha_Q(XY)=\alpha_Q(X)\alpha_Q(Y),\qquad
 \Pi_k\alpha_Q=\alpha_Q\Pi_k .
\end{equation}
Clifford-group-equivariant networks use these identities
\citep{ruhe2023}. For example,
\begin{equation}
 [LX]_c=\sum_{a,k}W^k_{ca}\Pi_kX_a,\quad
 [B(X,Y)]_c=\sum_{a,b,r,s,t}
 \theta^{rst}_{cab}\Pi_t((\Pi_rX_a)(\Pi_sY_b))
\end{equation}
are equivariant for invariant scalar parameters.
Invariant scalar gates add nonlinearity.
In Euclidean signature positive norms can be used; an arbitrary Euclidean
coefficient norm is not invariant under an indefinite orthogonal group.
For proper rotations the action can be written as a rotor sandwich.
Reflections require the appropriate grade involution for odd versors.

A learned fixed multivector multiplying $X$ on one side is not, by that
fact alone, equivariant: the coefficient must itself be invariant or
participate in a covariant kernel. This distinguishes guaranteed
Clifford-equivariant designs from the general use of Clifford neural
layers for coupled PDE fields \citep{brandstetter2023}.

In Euclidean dimension three,
\begin{equation}\label{eq:cl3}
 \operatorname{Cl}_3\simeq V_{0,+}\oplus V_{1,-}
                          \oplus V_{1,+}\oplus V_{0,-}.
\end{equation}
The scalar and vector grades read out directly; a bivector with coefficients
$(b_{12},b_{13},b_{23})$ corresponds to the axial vector
$(b_{23},-b_{13},b_{12})^\top$.
There is no independent degree-two STF carrier in a single channel.
In particular, $uv=u^\top v+u\wedge v$ retains scalar and antisymmetric
parts of an outer product but discards its STF component.
Layered nonlinear dependence can be rich without supplying an independent
high-degree hidden representation. Increasing the base dimension enlarges
the algebra exponentially; translation needs relative geometry or a richer
algebraic model.

\subsection{GATr and projective geometric algebra}

The Geometric Algebra Transformer (GATr) uses
$\operatorname{Cl}_{3,0,1}$ with $e_0^2=0$ and $e_i^2=1$ for
$i=1,2,3$ \citep{brehmer2023}. Its 16-dimensional multivectors encode
planes in grade one, lines in grade two, and points in grade three.
For instance,
\begin{equation}
 \pi=n_ie_i+de_0,\qquad
 P(x)=e_{123}-x_1e_{023}+x_2e_{013}-x_3e_{012}.
\end{equation}
Nonzero homogeneous multiples describe the same projective point.
This differs from interpreting grade one as Euclidean point coordinates.

A Euclidean motion acts on a plane by
$n'=Qn$, $d'=d-(Qn)^\top t$, extending to the algebra and mixing
coordinates within a grade. Thus rotation-only irrep constraints are
insufficient for the full action.
In the paper's representation, an equivariant linear map between multivector
channels has a nine-parameter form,
\begin{equation}
 L(X)=\sum_{k=0}^4w_k\Pi_kX+\sum_{k=0}^3v_ke_0\Pi_kX .
\end{equation}
Geometric products are equivariant.
A complementary-blade duality $\star$ defines the join
$J(X,Y)=\star^{-1}(\star X\wedge\star Y)$.
It is not multiplication by an inverse pseudoscalar, which does not exist
in the degenerate algebra.
The join carries an extra reflection-orientation sign; the
equivariant join uses a reference pseudoscalar coefficient:
$J_{\rm eq}(X,Y;Z)=z_{0123}J(X,Y)$.

Attention uses the degenerate invariant pairing
\begin{equation}
 \ip X Y_{\rm PGA}=\sum_{A:0\notin A}x_Ay_A,\qquad
 \alpha_{ij}=\operatorname{softmax}_j
 \left(\frac{\sum_c\ip{Q_{ic}}{K_{jc}}_{\rm PGA}}{\sqrt{8C}}\right).
\end{equation}
Equivariant value maps and invariant scores give equivariant weighted sums.
A generic 16-dimensional Euclidean dot product or coordinatewise activation
cannot replace these modules without rechecking the action.

For an output
$we_{123}+p_{023}e_{023}+p_{013}e_{013}+p_{012}e_{012}$,
finite-point decoding is
\begin{equation}
 x=\frac{(-p_{023},p_{013},-p_{012})^\top}{w},\qquad w\ne0.
\end{equation}
Homogeneous orientation signs cancel in the ratio.
At $w=0$ this is not a finite point, and near zero the map can be
ill-conditioned. Displacements can be formed from decoded point
differences; other outputs need their prescribed geometric extractors.
The algebra brings heterogeneous objects and translations into a common
finite representation, while requiring careful treatment of degeneracy,
join parity, and decoding. Grade four does not mean angular degree four,
and dense attention still has quadratic token interactions.

\subsection{EMLP: solving group constraints directly}

Equivariant multilayer perceptrons (EMLPs) construct legal weights from
matrix-group generators \citep{finzi2021}.
They can work in tensor, dual-tensor, and direct-sum bases without first
decomposing irreps. For a representation $\rho$,
\begin{equation}
 T_{r,s}=V^{\otimes r}\otimes(V^*)^{\otimes s},\qquad
 \rho_{r,s}(g)=\rho(g)^{\otimes r}\otimes
                         (\rho(g)^{-\top})^{\otimes s}.
\end{equation}
For a general matrix group, the vector and dual representations differ.
A legal $W:V_{\rm in}\to V_{\rm out}$ satisfies
$\rho_{\rm out}(g)W=W\rho_{\rm in}(g)$.
Lie algebra generators $A_\alpha$ and discrete generators $h_\beta$
give constraints
\begin{equation}
 d\rho_{\rm out}(A_\alpha)W-Wd\rho_{\rm in}(A_\alpha)=0,\quad
 \rho_{\rm out}(h_\beta)W-W\rho_{\rm in}(h_\beta)=0 .
\end{equation}
The Lie algebra generates the identity component locally by exponentials;
sufficient discrete generators cover the other components. Lie-algebra
constraints alone cannot establish reflection equivariance.

For column-wise vectorization, a continuous constraint block is
\begin{equation}
 C_\alpha=\Id_{\rm in}\otimes d\rho_{\rm out}(A_\alpha)
       -d\rho_{\rm in}(A_\alpha)^\top\otimes\Id_{\rm out}.
\end{equation}
Stacking constraints and finding an orthonormal null-space basis $Q$
gives $\operatorname{vec}W=Q\theta$ or the projection $QQ^\top w_0$.
Biases lie in the output fixed subspace.
In an irreducible basis this recovers the Schur block structure.
Legal linear maps do not legalize arbitrary nonlinearities; invariant
gates and equivariant bilinear contractions are needed.
The original implementation uses structured matrix/vector interactions,
rather than necessarily materializing every full tensor product.

Standard-vector outputs are already Cartesian; tensor outputs can be
reshaped under the prescribed index order. Euclidean STF projection
commutes with $\OO(3)$, but is not a general $\mathrm{GL}(3)$
intertwiner because the Euclidean metric is not preserved.
Translations require relative or homogeneous coordinates, or an explicit
affine head. Constraint solving generalizes to new groups, but its
null-space construction, numerical tolerance, and dense application can
be expensive. Complete linear intertwiner spaces do not establish
universality for every choice of hidden types and nonlinearities.

\subsection{Equivariant differential operators}

For a smooth field $f:\R^3\to V_{\ell,p}$, use
\begin{equation}
 [(Q,t)f](x)=D^{\ell,p}(Q)f(Q^{-1}(x-t)).
\end{equation}
The derivative introduces a polar-vector index, so
$\nabla f$ belongs to $V_{1,-}\otimes V_{\ell,p}$.
Projection gives
\begin{equation}
 \mathcal D_{\ell\to J}f
 =C^J_{1\ell}(\nabla\otimes f),\qquad
 |\ell-1|\leq J\leq\ell+1,\quad p_{\rm out}=-p.
\end{equation}
Higher derivative orders, independent couplings, and channel weights
produce linear equivariant differential layers.
Gradient, divergence, curl, and Laplacian are low-order examples:
gradient maps scalars to polar vectors, divergence maps polar vectors
to scalars, curl maps polar to axial vectors, and Laplacian preserves type.
The chain rule supplies the derivative representation; CG projection
and constant-coefficient translation equivariance complete the proof.
PDO-eConvs develop differential-operator-based convolution constructions
with explicit discretization considerations \citep{shen2020}.

Outputs can be geometric derivatives or fixed STF reconstructions.
On a manifold, covariant derivatives and a connection replace ordinary
derivatives. Smooth continuum identities such as
$\nabla\times\nabla s=0$ and $\nabla\cdot(\nabla\times v)=0$
can encode additional structure.
Finite differences, boundary handling, interpolation, and irregular point
sampling need separate compatibility checks; high derivatives also amplify
noise. Continuous symmetry, grid-preserved subgroups, and approximation
order are different guarantees.

\section{Efficient higher-degree equivariant computation}\label{sec:efficient}

A faster implementation may exploit special input structure, restrict the
operator family, or compute a smaller output. These are distinct sources of
savings. We use \eqref{eq:general-bilinear} as the reference for path freedom,
while recording when an operator is an edge kernel, an arbitrary feature
product, or an uncontracted set of CG outputs.

\begin{figure}[htbp]
 \centering
 \includegraphics[width=\linewidth]{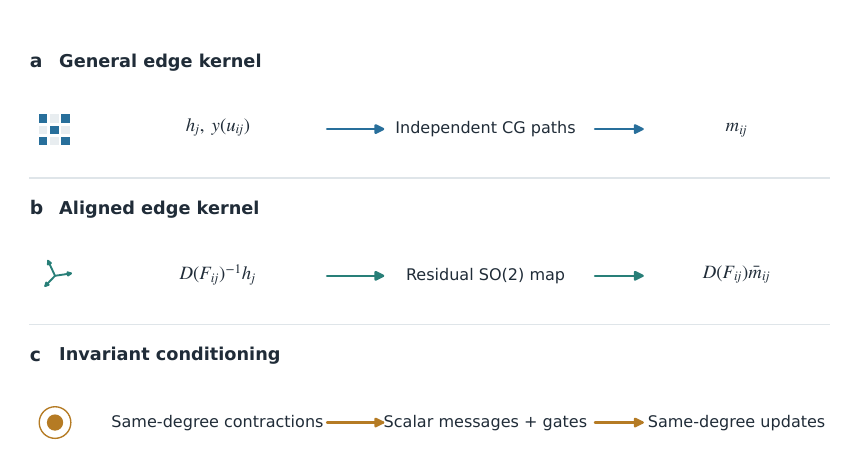}
 \caption{Three routes for high-degree message passing. Aligned computation
 exploits the edge factor and residual-group constraints. Invariantly
 conditioned propagation uses scalar summaries to control same-degree
 updates. These diagrams specify different computational mechanisms;
 equivalence requires matched admissible paths and parameter constraints.}
 \label{fig:message-routes}
\end{figure}

\subsection{Edge alignment and residual SO(2): eSCN}

For each edge direction $u$, choose $F(u)\in\SO(3)$ satisfying
$F(u)e_z=u$. Alignment gives
$\bar h^\ell=D^\ell(F(u)^\top)h^\ell$.
At the north pole, only harmonic magnetic index zero survives.
The CG magnetic selection rule therefore becomes equality of input and
output magnetic indices in a complex basis. In real coordinates, degree
restrictions to $\SO(2)$ contain a scalar $m=0$ block and two-dimensional
blocks for each $m>0$. The latter have general commuting form
\begin{equation}\label{eq:so2-block}
 \begin{pmatrix}a'_m\\b'_m\end{pmatrix}
 =
 \begin{pmatrix}A_m(d)&-B_m(d)\\B_m(d)&A_m(d)\end{pmatrix}
 \begin{pmatrix}a_m\\b_m\end{pmatrix}.
\end{equation}
Here $a_m,b_m$ stack all degrees $\ell\geq m$ and multiplicities.
Cross-degree mixing is permitted because the local symmetry is the
restricted $\SO(2)$ action, not a position-independent $\SO(3)$ layer.
The global message rotates the local output back:
$m_{ij}=D(F(u_{ij}))\mathcal A(d_{ij})D(F(u_{ij})^\top)h_j$.
This is the core eSCN construction \citep{passaro2023}.

A frame is not unique. For global $R$,
$F(Ru)=RF(u)k(R,u)$ with $k\in\SO(2)$.
Local inputs differ by $D(k^{-1})$; since $\mathcal A$ intertwines the
residual group, that factor cancels on reconstruction.
Thus the global operator can be well defined even when a particular frame
chart switches discontinuously. Collisions still leave the edge direction
undefined, and floating-point chart transitions need numerical checks.

For complete equivalence to unrestricted edge kernels between degrees up to
$L$, all admissible edge-filter degrees may be required, up to $2L$.
If a baseline also truncates filter degree at $L$, unrestricted local
$\SO(2)$ blocks can describe a larger family; additional linear constraints
are needed for an identical comparison.
Truncating $|m|\leq M<L$ instead restricts the local operator.
For fixed multiplicity, block application and dense degree-wise Wigner
rotations cost $O(L^3)$.
This exploits one factor being an edge-direction harmonic and is not an
algorithm for multiplying two arbitrary high-degree states.

The original eSCN readout synthesizes a spherical signal $f_i(q)$ and uses
separate pointwise networks:
\begin{equation}
 E=\sum_i\int_{S^2}p_E(f_i(q))\dd\Omega(q),\qquad
 F_i=\int_{S^2}q\,p_F(f_i(q))\dd\Omega(q).
\end{equation}
The energy is invariant and the direct force is equivariant in the exact
integral formulation. Independent heads do not establish
$F_i=-\nabla_{x_i}E$; finite quadrature adds a separate error.
A degree-one coefficient head is a compatible alternative rather than this
specific readout.

\subsection{EquiformerV2: aligned attention and spherical nonlinearities}

\model{EquiformerV2} places aligned operators inside equivariant attention
\citep{liao2024}. For invariant edge attributes $s_{ij}$, write
\begin{equation}
 \bar x_{ij}=D(F_{ij}^\top)[h_i\oplus h_j],\qquad
 z_{ij}=\mathcal A_1(s_{ij})\bar x_{ij}.
\end{equation}
The concatenation is on multiplicities. Attention features taken from
residual-$\SO(2)$ invariant $m=0$ components give
$e_{ij}=w^\top\operatorname{LeakyReLU}(\operatorname{LN}(a_{ij}))$
and $\alpha_{ij}=\operatorname{softmax}_j(e_{ij})$.
A value branch applies a compatible activation and second aligned map,
then reconstructs $D(F_{ij})\alpha_{ij}\mathcal A_2(z_{ij}^{\rm val})$.
Residual-group equivariance and invariant weights prove the rotation law.

The separable spherical activation splits zero-degree channels into two
sets. One is activated directly; the other enters spherical synthesis
with the nonzero-degree features, followed by pointwise SiLU and projection
back to nonzero degrees:
\begin{equation}
 \mathcal N(s_a,s_b,h_{>0})=
 \operatorname{SiLU}(s_a)\oplus
 P_{>0}\mathcal S^*\operatorname{SiLU}(\mathcal S(s_b\oplus h_{>0})).
\end{equation}
Here $\mathcal S^*$ is the exact harmonic analysis map in the continuum,
or its stated numerical approximation, not an unconditional inverse to
any sampled synthesis matrix.
Separable normalization uses scalar normalization for degree zero and an
invariant scale shared across nonzero degrees, for example
\begin{equation}
 \sigma_{>0}^2=\frac1L\sum_{\ell=1}^L
 \frac1{C(2\ell+1)}\sum_{c,m}|h_{c,m}^\ell|^2,\qquad
 \widetilde h_{c,m}^\ell=
 \frac{\gamma_c^\ell h_{c,m}^\ell}{\sqrt{\sigma_{>0}^2+\varepsilon}}.
\end{equation}
Gains are shared over geometric indices; nonzero-degree additive biases
are excluded.
The original energy head produces and sums degree-zero features, while
its direct force head uses an additional equivariant attention block
and degree-one output. This differs from eSCN's spherical force integral.
Derivative-based forces are a separate configuration with their own cost.

\subsection{Spherical pointwise nonlinearities and quadrature}

For $f_h(q)=\sum_{\ell m}h_{\ell m}y_{\ell m}(q)$, define
\begin{equation}\label{eq:spherical-nonlinearity}
 \mathcal N(h)_{\ell m}=
 \int_{S^2}\sigma(f_h(q))y_{\ell m}(q)\dd\Omega(q),\qquad\ell\leq L'.
\end{equation}
Pointwise $\sigma$ commutes with pullback, and orthogonal projection onto a
rotation-invariant spectral subspace commutes with rotation.
Exact spectral truncation is consequently equivariant even if
$\sigma(f_h)$ is not bandlimited.

With sampled synthesis matrices $S_L,S_{L'}$ and weight matrix $W$,
$\mathcal N_Q(h)=S_{L'}^\top W\sigma(S_Lh)$.
The identity $S_L^\top WS_L=\Id$ only establishes accurate \emph{linear}
analysis on the input space.
If $\sigma$ is a degree-$r$ polynomial and the input bandwidth is $L$,
output bandwidth is at most $rL$; quadrature exact for spherical polynomials
through degree $rL+L'$ suffices to recover the target coefficients.
General SiLU, ReLU, and MLPs lack this finite-degree condition.
Grid refinement and independent rotation tests are therefore necessary.

Ordinary scalar spherical fields contain parity $(-1)^\ell$ at degree
$\ell$. An additional field-value parity $\eta$ changes this to
$\eta(-1)^\ell$; nonlinearities must respect the resulting type.
Arbitrary parity channels cannot all be synthesized as one ordinary
scalar field \citep{e3nns2}.
For $Q=\Theta(L^2)$, dense analysis/synthesis costs $O(L^4)$;
separable harmonic transforms commonly reduce this to $O(L^3)$.
Counting only the $O(Q)$ pointwise activation misses most of the layer.

\subsection{Gaunt products and their missing couplings}

Multiplying two scalar spherical functions and projecting is equivariant
\citep{luo2024}. In complex orthonormal conventions,
\begin{equation}\label{eq:gaunt}
 z_{\ell m}=\sum_{\ell_1m_1,\ell_2m_2}
 G^{\ell m}_{\ell_1m_1,\ell_2m_2}a_{\ell_1m_1}b_{\ell_2m_2},\qquad
 G^{\ell m}_{\ell_1m_1,\ell_2m_2}
 =\sqrt{\frac{(2\ell_1+1)(2\ell_2+1)}{4\pi(2\ell+1)}}
 C^{\ell0}_{\ell_10,\ell_20}C^{\ell m}_{\ell_1m_1,\ell_2m_2}.
\end{equation}
The zero-magnetic-index coefficient vanishes when
$\ell_1+\ell_2+\ell$ is odd. In particular, the degree-one branch of
$V_1\otimes V_1$ is absent. In Cartesian language it is the cross-product
channel of \cref{fig:vector-product}.
Pointwise scalar multiplication and a general bilinear CG layer are
therefore different operators \citep{xie2025}.

Finite spherical harmonics can be converted to finite two-dimensional
Fourier expansions. Multiplication becomes a zero-padded convolution of
Fourier coefficients; the return analysis must retain spherical measure
and normalization. It is not an ordinary planar inverse FFT alone.
Input/output degree weights in a fixed number of branches give separable
path coefficients, and cannot restore paths whose Gaunt coefficient is zero.
Common structured conversions lead to $O(L^3)$ angular cost for a contracted,
fixed-multiplicity output. Requesting separate results for every input-degree
pair or arbitrary independent path weights changes the task and can change
the cost. Output types and basis conversion remain necessary for readout.

\subsection{Complete CG computation with vector spherical harmonics}

A complete-output task retains
$z_{\ell_1,\ell_2,J,M}=[a^{\ell_1}\otimes_{\cg}b^{\ell_2}]_{JM}$
separately for every input pair and allowed output degree.
For one input copy per degree through $L$, its output count is
\begin{equation}\label{eq:full-cg-size}
 \sum_{\ell_1,\ell_2=0}^L
 \sum_{J=|\ell_1-\ell_2|}^{\ell_1+\ell_2}(2J+1)
 =\left(\sum_{\ell=0}^L(2\ell+1)\right)^2=(L+1)^4 .
\end{equation}
This task has an $\Omega(L^4)$ output-writing lower bound when materialized.
It is larger than a layer that contracts paths into $O(L^2)$ outputs.

\citet{xie2026} introduce vector-spherical-harmonic computations recovering
the missing scalar-Gaunt interactions.
For representation-valued functions $f:S^2\to V_s$, the action is
$[\rho_s(R)f](q)=D^s(R)f(R^{-1}q)$ and tensor harmonics are
\begin{equation}
 \mathbf Y_{JM}^{\ell,s}(q)
   =\sum_{n,a}C^{JM}_{\ell n,sa}Y_{\ell n}(q)e_a .
\end{equation}
$J$ is total degree, $\ell$ orbital degree, and $s$ the value type.
These indices are different. For $s=1$, copies with
$\ell=J-1,J,J+1$ can occur.
Suitable synthesis, pointwise vector cross products, and analysis give a
known scalar multiple $\gamma$ of a desired CG path.
Recoupling identifies $\gamma$ through Wigner $9j$ factors.
For each admissible degree triple other than $(0,0,0)$, suitable orbital
copies provide a nonzero factor; at most nine input-copy combinations
suffice for each degree pair \citep[Theorem 5.2 and Corollary 5.3]{xie2026}.
The all-scalar case is ordinary multiplication.
Dividing by that known nonzero factor recovers the path.
Auxiliary vector values do not restrict the network's total degrees to
$J\leq1$.

Under fast harmonic-transform assumptions, the complete-output algorithm
has $O(L^4\log^2L)$ cost, near the output count.
The result is an algorithmic improvement for the stated task, rather than
a universal latency claim for small-$L$ neural layers.
Precomputation, transform constants, numerical conditioning, output storage,
and backward computation remain relevant.
Reflections require tracking the axial type of the pointwise cross product.

\subsection{Conjugation-covariant matrices}

Let $U_j$ be a spin-$j$ unitary representation with $n=2j+1$.
The conjugation action $A\mapsto U_j(R)AU_j(R)^\dagger$ is well defined
on $\SO(3)$ even for half-integer $j$, because its two lifts differ only
by a scalar sign. As a representation,
\begin{equation}
 \operatorname{End}(V_j)\simeq
 V_j\otimes V_j^*\simeq\bigoplus_{\ell=0}^{2j}V_\ell .
\end{equation}
Hermitian matrices form a real carrier with one copy of every degree;
for $L=2j$ its real dimension is still $(L+1)^2$.
An orthonormal operator basis is
\begin{equation}
 T_{\ell m}^{(j)}
 =\sum_{a,b=-j}^j(-1)^{j-b}
 C^{\ell m}_{ja,j(-b)}|ja\rangle\langle jb|,\qquad
 a_{\ell m}=\tr((T_{\ell m}^{(j)})^\dagger A).
\end{equation}
Real Hermitian combinations give real coefficient coordinates.
Related matrix-covariant constructions connect this representation with
molecular property learning \citep{maennel2024}.

Matrix multiplication respects conjugation. Hermitian closure can be
maintained by
$J(A,B)=(AB+BA)/2$ and $K(A,B)=(AB-BA)/(2\mathrm i)$,
plus real channel mixing, identity bias, and invariant trace gates.
Analytic matrix functions also commute with conjugation; entrywise
nonlinearities generally do not.
Multiplication has fixed irrep structure constants:
\begin{equation}\label{eq:matrix-gamma}
 \tr(T_{\ell m}^\dagger T_{\ell_1m_1}T_{\ell_2m_2})
 =\gamma_j(\ell_1,\ell_2,\ell)
                  C^{\ell m}_{\ell_1m_1,\ell_2m_2}.
\end{equation}
The scalar coefficients are determined by $6j$ factors and may vanish.
Thus one matrix product does not give independently learnable weights
on every path. A completeness result with growing resources does not
remove this fixed-layer restriction \citep{xie2025}.

If $H(v)=\sum_av_aJ_a$ with $[J_a,J_b]=\mathrm i\epsilon_{abc}J_c$,
then $K(H(v),H(w))=H(v\times w)/2$.
This explicitly retains an antisymmetric interaction absent from scalar
Gaunt multiplication.
For reflections one can use parity-labeled matrix copies,
$\rho_p(Q)A=p^{(1-\det Q)/2}U_j((\det Q)Q)AU_j((\det Q)Q)^\dagger$.
Products have parity $p_1p_2$ and identity bias belongs only to the
positive-parity scalar component.
STF readout first projects onto the required degree.
For $j>0$ its vector coordinate can be recovered through
$v_a=3\tr(J_aA)/(j(j+1)(2j+1))$ for a component $H(v)$.

Fixed-branch matrix multiplication costs $O(L^3)$ by conventional dense
arithmetic. Dense coordinate conversion between $O(L^2)$-dimensional
spaces costs $O(L^4)$; exploiting magnetic-index structure can reduce
particular conversions, but a real implementation must actually realize
that structure. Storage, complex constants, and closure operations must
also be included.

\subsection{E3x FusedTensor}

E3x provides a concrete real matrix-fusion layer \citep{e3xfused,e3xoverview}.
With integer $j=\lceil\max(L_1,L_2,L_3)/2\rceil$, real spin-$j$ matrices
and reshaped real CG tensors give an orthonormal matrix basis
$(Q_{\ell m})_{ab}=C^{\ell m}_{ja,jb}$, $0\leq\ell\leq2j$.
For channel $c$ and inversion parities $p,q$,
\begin{equation}
 X_c^p=\sum_{\ell m}a_{c\ell p}x^p_{c\ell m}Q_{\ell m},\quad
 Y_c^q=\sum_{\ell m}b_{c\ell q}y^q_{c\ell m}Q_{\ell m},\quad
 z^s_{c\ell m}=
 \sum_{pq=s}d_{c\ell pq}\tr(Q_{\ell m}^\top X_c^pY_c^q).
\end{equation}
Absent degrees are zero-padded. Matrix multiplication is channelwise;
neighboring same-type linear maps can mix channels.
Synthesis, conjugation-covariant multiplication, projection, and parity
multiplication prove equivariance.
Effective path weights factor as
$a_{c\ell_1p}b_{c\ell_2q}d_{c\ell pq}
\gamma_j(\ell_1,\ell_2,\ell)$, explaining their lower parameter freedom.
The output is already in real irrep coordinates and can use fixed STF
readout. Omitting pseudotensor outputs requires the joint degree/parity
criterion, not simply dropping every negative-parity component.
The documented complete implementation costs $O(L^4)$, including
conversions; its $O(L^3)$ multiplication core is not the entire layer.
At small degrees a conventional tensor layer can be faster on accelerators.

\subsection{Casimir polynomial filters as an illustrative construction}

For Hermitian generators $J_a$, the adjoint Casimir is
\begin{equation}
 \mathcal C(A)=\sum_a[J_a,[J_a,A]]
 =2j(j+1)A-2\sum_aJ_aAJ_a,\qquad
 \mathcal C(T_{\ell m})=\ell(\ell+1)T_{\ell m}.
\end{equation}
It is self-adjoint and positive semidefinite in the Hilbert--Schmidt metric.
The invariant generator sum proves that it commutes with conjugation.
Consequently a polynomial filter $A'=p(\mathcal C)A$ multiplies degree
$\ell$ by $p(\ell(\ell+1))$ and remains equivariant.
This is a mathematical construction illustrating structured spectral
control, not a claim of a new established model or measured advantage.

Arbitrary responses on $L+1$ degrees can be interpolated with a degree-$L$
polynomial:
\begin{equation}
 p(t)=\sum_{\ell=0}^Lw_\ell
 \prod_{k\ne\ell}\frac{t-k(k+1)}{\ell(\ell+1)-k(k+1)}.
\end{equation}
Restricting polynomial degree to $q\ll L$ gives only $q+1$ scalar
spectral parameters.
In the magnetic basis, $J_z$ is diagonal and $J_\pm$ are banded.
One application of $\mathcal C$ then costs $O(L^2)$ and a degree-$q$
recurrence $O(qL^2)$ for fixed channels.
Unrestricted degree responses generally return this bound to $O(L^3)$;
already cached irrep coefficients can instead be scaled in $O(L^2)$.
High-degree interpolation also needs numerical conditioning.
Since $\mathcal C(\Id)=0$, $\tr(p(\mathcal C)A)=p(0)\tr A$:
linear filtering alone does not transfer high-degree information into an
energy scalar.

\subsection{Channel factorization and invariantly conditioned higher degrees}

Channel and path restrictions can be studied independently.
A CP-type decomposition of multiplicity weights is
\begin{equation}
 W^{\ell_1\ell_2\ell_3}_{c_1c_2c_3}
 =\sum_{r=1}^{R_*}
 A^{\ell_3}_{c_3r}B^{\ell_1}_{rc_1}C^{\ell_2}_{rc_2}
 t_r^{\ell_1\ell_2\ell_3}.
\end{equation}
Input/output channel maps and CG products remain equivariant at every rank.
Restricting $R_*$ bounds corresponding matrix-flattening ranks.
Further factorizing $t_r^{\ell_1\ell_2\ell_3}$
as $a_{r\ell_1}b_{r\ell_2}c_{r\ell_3}$ additionally ties angular-path
weights. Neither factorization creates missing Gaunt paths.
Full angular evaluation can still cost $O(R_*L^5)$ in a direct
conventional CG computation; reducing channels alone does not establish
a cubic angular algorithm.

More restricted updates retain high degrees but communicate through
invariants. In \eqref{eq:conditional}, a fixed node update satisfies
\begin{equation}\label{eq:gate-span}
 \Span\{(h')_c^{\ell,p}\}_c
 \subseteq\Span\{h_c^{\ell,p}\}_c .
\end{equation}
It cannot create an absent type or a new geometric direction within that
block unless additional geometric messages enter. This is an operator-level
statement; repeated injection of edge harmonics changes the available span.
Fixed-channel gating costs $O(L^2)$ once gates are available, while all-pair
channel Gram features cost $O(C^2L^2)$.

\subsection{HEGNN and GotenNet: high-degree states without general products}

\model{HEGNN} augments scalar/coordinate states with harmonic moments
\citep{cen2024}:
\begin{equation}
 v_i^{0,\ell}=\frac1{|\cN(i)|}\sum_ja_{ij}^\ell y_\ell(u_{ij}),\quad
 z_{ij}^\ell=\ip{v_i^\ell}{v_j^\ell},\quad
 \Delta v_i^\ell=\frac1{|\cN(i)|}
       \sum_j\phi_v^\ell(m_{ij})(v_i^\ell-v_j^\ell).
\end{equation}
Messages depend on the scalar features, distances, and $z_{ij}^\ell$
across degrees, with EGNN-like coordinate updates.
Empty neighborhoods need a zero-initialization convention.
Orthogonal inner products make messages invariant; weighted same-degree
differences remain equivariant. At initialization the addition theorem
expresses these contractions as weighted Legendre moments of cross-neighborhood
angles. Such moments need not recover the identities of every edge pair.
Natural-parity initialization and scalar gates also cannot generate missing
opposite-parity types.
The paper's dynamical MD17 setting predicts future coordinates, rather than
the standard energy/force regression target; its readout should be interpreted
accordingly. STF and conservative-force heads are further extensions.

\model{GotenNet} maintains scalar nodes and edges together with
$X_i^\ell\in\R^{(2\ell+1)\times C}$ \citep{aykent2025}.
Invariant attention and radial information generate coefficients for
\begin{equation}
 \Delta X_i^\ell=
 \sum_j\left[y_\ell(u_{ij})(a_{ij}^\ell)^\top+
                   X_j^\ell\diag(c_{ij}^\ell)\right].
\end{equation}
The hierarchical refinement projects channels,
$Q_i^\ell=X_i^\ell W_Q$, $K_j^\ell=X_j^\ell W_K^\ell$,
then forms, in a channelwise formulation,
$w_{ij,c}=\sum_{\ell,m}Q_{i,mc}^\ell K_{j,mc}^\ell$.
These invariants update edge scalars; norm-conditioned channel gates update
nodes. A full channel Gram matrix is also invariant but has a different
shape and cost from the vector $w_{ij,c}$.
Natural-parity harmonics, same-degree propagation, invariant attention,
and scalar gates prove equivariance for this structural formulation.
Task heads must be specified separately; predicting an isotropic
polarizability average is a scalar task and does not establish a full
tensor readout.

Both examples retain genuine high-degree irrep carriers while avoiding a
general non-scalar CG product.
Cross-degree influence through scalar summaries is useful but differs from
independent non-scalar coupling paths. Their meaningful comparison is with
models of matched task, state information, readout, and resource budget.

\section{Implicit directional fields and deferred readout}\label{sec:implicit}

An implicit state delays a full spectral expansion. Its geometric meaning
still requires a latent group action and an equivariant decoder.
This separation is useful when a task asks for a few directions or tensor
contractions. It offers less advantage when all coefficients or many repeated
inner products are needed.

\begin{figure}[tb]
 \centering
 \includegraphics[width=\linewidth]{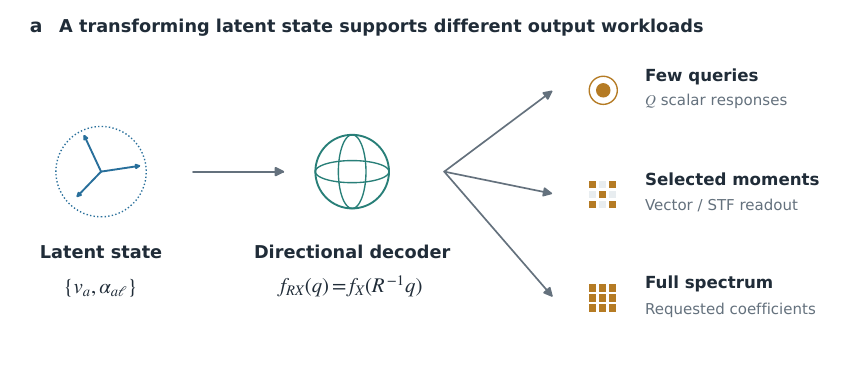}
 \caption{Deferred readout separates the latent state's group action from
 observation. A few directional queries, selected tensor moments, and a
 full coefficient expansion request different work. Latent construction
 and decoder evaluation remain part of the cost in every case.}
 \label{fig:implicit}
\end{figure}

\subsection{Directional STF dictionaries}

Let $H_\ell(v)=\STF(v^{\otimes\ell})$. A directional dictionary represents
\begin{equation}\label{eq:direction-dictionary}
 T^\ell=\sum_{a=1}^K\alpha_{a\ell}H_\ell(v_a),\qquad0\leq\ell\leq L,
\end{equation}
by storing vectors $v_a$ and invariant coefficients, rather than dense
rank-$\ell$ arrays. This is an illustrative construction from the STF
definition, not a claim of a uniquely named architecture.
Polar dictionary vectors with ordinary scalar coefficients yield natural
parity $(-1)^\ell$.
The contraction kernel $K_\ell(v,w)=H_\ell(v):H_\ell(w)$ has the
division-free recurrence \eqref{eq:solid-recurrence}.
Thus, without constructing $T^\ell$ explicitly,
\begin{equation}
 f(q)=\sum_{a,\ell}\alpha_{a\ell}K_\ell(v_a,q),\qquad
 T^\ell:S^\ell=\sum_{a,b}\alpha_{a\ell}\beta_{b\ell}
                                      K_\ell(v_a,w_b).
\end{equation}
Invariant Gram-conditioned updates
$v'_a=\sum_b\beta_{ab}(G,s)v_b$ and
$\alpha'=\psi(G,\alpha,s)$ preserve tensor equivariance.
Dictionary-index permutations must also be respected if the atoms are
unordered.

For fixed channel count, storing this state costs $O(KL+K)$;
$Q$ directional queries cost $O(KQL)$ and all-degree inner products between
two $K$-atom states cost $O(K^2L)$.
Cached full irrep coefficients instead cost $O(L^2)$ storage,
$O(QL^2)$ queries by direct evaluation, and $O(L^2)$ same-degree inner
products. Dictionary query/storage advantages generally require $K<L$,
and the inner-product advantage requires $K^2<L$, at the level of these
operation counts. Constructing atoms and weights is additional work.

For fixed directions, the span at degree $\ell$ has dimension at most $K$,
compared with $2\ell+1$ for a full irrep.
Learnable directions enlarge the representable set but do not provide
unlimited independent spectral freedom. Products and sums can also increase
the required number of dictionary atoms. Compressing back to fixed $K$
requires a specified equivariant compression map; algebraic closure is not
automatic. Full tensor readout still pays its output-size cost.

\subsection{Gram-conditioned queries and orbit separation}

For a vector latent matrix $V=[v_1,\ldots,v_K]$ and query $q\in S^2$,
consider
\begin{equation}\label{eq:gram-query}
 \Phi(V;q)=\phi_\theta(V^\top V,V^\top q).
\end{equation}
Its arguments are the Gram data of the augmented ordered vector list
$[V,q]$, since $q^\top q=1$ is fixed.
For every $Q\in\OO(3)$,
$\Phi(QV;Qq)=\Phi(V;q)$, equivalently
$\Phi(QV;q)=\Phi(V;Q^\top q)$.
This identity holds at deficient rank without a frame or inverse.

\begin{proposition}[Gram orbit separation]\label{prop:gram-orbits}
For real matrices $A,B$ with the same row dimension,
$A^\top A=B^\top B$ if and only if $B=QA$ for some orthogonal $Q$.
\end{proposition}
\begin{proof}
The map $Ac\mapsto Bc$ is well defined because
$\norm{Ac}^2=c^\top A^\top Ac=c^\top B^\top Bc=\norm{Bc}^2$.
Polarization shows that it is an isometry of column spans.
Extend orthonormal bases of those spans to the ambient space to obtain
an orthogonal extension $Q$. The converse is immediate.
\end{proof}

On a compact invariant domain, Gram data therefore identify the
$\OO(3)$ orbit space. A continuous invariant target descends continuously
to the compact image of this map, and a sufficiently expressive scalar
approximator can approximate that descended function
\citep{villar2021}. This is an existence statement for ordered vectors,
not a cost bound for a compact latent model.
If $V$ is itself a lossy summary of the original configuration, orbit
separation of $V$ cannot recover the lost information.

For unordered columns, $V\mapsto VP$ induces
$(G,s)\mapsto(P^\top GP,P^\top s)$.
The decoder must satisfy
$\phi(P^\top GP,P^\top s)=\phi(G,s)$ or use an appropriate set/graph
construction. Gram-only queries also impose reflection invariance.
An $\SO(3)$-specific decoder can include oriented volumes of all relevant
augmented vectors, including $\det[v_a,v_b,q]$ where needed.
This separates chirality-sensitive outputs from the larger
$\OO(3)$ symmetry.

\subsection{RENI: a conditional spherical illumination field}

RENI uses ordered vector latent codes $Z\in\R^{3\times K}$ and a
spherical radiance decoder \citep{gardner2022}.
Its full-rotation construction has input invariants
$Z^\top q$ and $Z^\top Z$:
\begin{equation}
 f_\theta(q,Z)=\operatorname{SIREN}_\theta
                    ([Z^\top q;\operatorname{vec}(Z^\top Z)]) .
\end{equation}
The concatenated inputs are jointly invariant, so sine activations in the
scalar MLP preserve the decoder identity.
They are not coordinatewise sine activations on geometric vectors.
RGB components are scalar color channels, not a Cartesian spatial vector.
The radiance model predicts normalized log-HDR values and applies the
corresponding inverse normalization to recover radiance. FiLM
conditioning was explored separately from the concatenated conditioning
in the adopted configuration.

For natural illumination, the paper retains an upright direction and
uses the subgroup of rotations about the vertical axis.
Writing $q_y=e_y^\top q$ and $P_{xz}$ for horizontal projection, its
invariant inputs include
\begin{equation}
 (q_y,(P_{xz}Z)^\top P_{xz}q,\norm{P_{xz}q}),\qquad
 (e_y^\top Z,(P_{xz}Z)^\top P_{xz}Z).
\end{equation}
The trained upright model should consequently be described by its actual
$\SO(2)$ symmetry, rather than arbitrary three-dimensional rotations.
The full-Gram construction has the larger joint orthogonal invariance.

The original variational auto-decoder learns a shared decoder and
per-image latent distributions, with latent fitting for new images.
A decoder transformation identity does not establish that every external
latent fitting or encoding algorithm is equivariant.
Environment-map queries are the actual outputs.
Directional vector and STF moments are compatible geometric extensions,
computed separately for each color channel and inheriting the model's
actual symmetry group.
Finite latent capacity, $O(K^2)$ Gram conditioning, query-time decoding,
and latent optimization all affect cost. High-frequency responses do not
imply independent control of every high-degree coefficient.

\subsection{Function-space updates and normalized readout}

A general directional model maps configurations into $C(S^2,\R^C)$
with the action \eqref{eq:field-action}.
One representative continuous update is
\begin{equation}
 g_c(q)=\sum_d\int_{S^2}\kappa_{cd}(q^\top u;s)f_d(u)\dd\Omega(u),
 \qquad f_c'(q)=\sigma_c(g(q)),
\end{equation}
where $s$ is invariant. Changing variables proves equivariance.
The Funk--Hecke formula gives its linear spectral response
\begin{equation}
 g_{c,\ell m}=\sum_d\lambda_{cd,\ell}f_{d,\ell m},\qquad
 \lambda_{cd,\ell}=2\pi\int_{-1}^1\kappa_{cd}(t;s)P_\ell(t)\dd t.
\end{equation}
This agrees with the Schur constraint; cross-degree interactions enter
through nonlinearity. A latent implementation need not explicitly evaluate
this integral, and the formula is not attributed as the default update
of every neural-field model.

To recover an STF tensor $T$ from its directional polynomial
$f_T(q)=T:q^{\otimes\ell}$, the normalized moment is
\begin{equation}\label{eq:normalized-moment}
 \mathcal R_\ell[f]=\frac{(2\ell+1)!!}{4\pi\,\ell!}
     \int_{S^2}f(q)\STF(q^{\otimes\ell})\dd\Omega(q),\qquad
 \mathcal R_\ell[f_T]=T.
\end{equation}
The identity follows from isotropic integration on the STF subspace, as
in \cref{app:stf}. Degree one has factor $3/(4\pi)$ and degree two
$15/(8\pi)$. These moments produce only their selected STF types;
an arbitrary matrix also needs trace and antisymmetric components.

Finite quadrature needs adequate exactness or demonstrated convergence.
A nonlinear field can have unbounded bandwidth, and a fixed grid does
not permute exactly under every rotation.
An energy derived from a field may instead be differentiated to obtain
forces; this generally differs from its first directional moment.
Latent updates, queries, quadrature, reconstruction, and derivatives all
belong in a complete equivariance and cost assessment.

\section{Expressivity, complexity, and numerical reliability}\label{sec:comparison}

The preceding constructions suggest a more informative comparison than a
single hierarchy from scalars to tensors. Information can reside in a
coordinate collection, a representation-valued state, a moving sampling
domain, or a decoder. Computation can expose different portions of that
information. A useful assessment must specify both.

\subsection{Three distinct completeness questions}

We distinguish three questions about a chosen finite mathematical task.
\emph{Representation coverage} asks whether the carrier contains the
required geometric types and multiplicities.
\emph{Operator coverage} asks whether a layer can realize the intended
family of intertwiners, including independent paths and channel couplings.
\emph{Readout coverage} asks whether the available state and output map
can supply the target quantity, with its required parity, rank, and
physical constraints.
None of these alone establishes universality of a finite deep network.

\Cref{tab:decision} summarizes construction-specific benefits, costs, and
failure conditions. Its icons identify the source of a mathematical
qualification, rather than an empirical quality score. This distinction
is useful because exact equivariance, complete bilinear interaction, and
continuity can vary independently.

\begingroup\small
\begin{longtable}{@{}P{.19\linewidth}P{.10\linewidth}P{.30\linewidth}P{.32\linewidth}@{}}
\caption{Practical tradeoffs by construction. Icons:
\statusicon{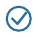} finite algebraic construction;
\statusicon{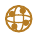} numerical sphere integration;
\statusicon{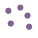} sampled group averaging;
\statusicon{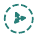} a frame-domain or regularity condition.
The first icon still presumes correct types, neighborhoods, and preprocessing.
These are mathematical mechanisms, with no universal accuracy or speed ranking.}
\label{tab:decision}\\
\toprule
Construction & Status & Useful property & Main cost or limitation\\\midrule\endfirsthead
\toprule
Construction & Status & Useful property & Main cost or limitation\\\midrule\endhead
\bottomrule\endfoot
Radial invariants\newline(SchNet) & \statusicon{exact} &
Scalar hidden updates; conservative forces via energy gradients &
Local aggregation can lose relations. Force training adds coordinate
derivatives.\\\addlinespace
Scalar--vector\newline(PaiNN, GVP) & \statusicon{exact} &
Cartesian direction channels and invariant Gram feedback &
Hidden degrees zero/one in these models. Nonlinear tensor readouts remain
possible.\\\addlinespace
Irrep / STF products & \statusicon{exact} &
Explicit types and independent admissible CG paths &
Path count, channel mixing, memory and coordinate derivatives.\\\addlinespace
Aligned kernels\newline(eSCN, EquiformerV2) &
\statusicon{exact}\ \statusicon{quadrature} &
Edge-aware reduction to residual $\SO(2)$ maps &
Requires stated filter/order ranges; spherical activation adds quadrature
error.\\\addlinespace
Matrix fusion\newline(FusedTensor) & \statusicon{exact} &
Dense arithmetic over a chosen full degree range &
Tied path weights and conversion costs; fewer parameters do not mean
equal operator freedom.\\\addlinespace
High-degree gates\newline(HEGNN-style) & \statusicon{exact} &
High-degree states with same-degree contractions &
Invariant communication restricts non-scalar couplings and local
spans.\\\addlinespace
Local frames\newline(ClofNet, FA) & \statusicon{domain} &
Ordinary predictors in moving coordinates &
Nondegenerate domain, residual gauge, permutation rules, frame count and
derivatives.\\\addlinespace
Geometric algebra\newline(Clifford / GATr) & \statusicon{exact} &
Products for typed geometric objects; PGA includes translations &
Finite algebra limits types; homogeneous output division can be
ill-conditioned.\\\addlinespace
Implicit fields & \statusicon{exact}\ \statusicon{quadrature} &
Selected queries without a full spectral expansion &
Latent capacity, update equivariance, moment quadrature and repeated-query
cost.\\\addlinespace
Group averaging\newline(Haar Monte Carlo) & \statusicon{sample} &
Architecture-independent averaging; equivariant expectation &
Finite-sample residual and variance; $M$ backbone evaluations.\\
\end{longtable}
\endgroup

\begin{proposition}[Coordinate equivalence and operator families]
\label{prop:coordinate}
Suppose $B:\cH_1\to\cH_2$ is invertible and
$B\rho_1(g)=\rho_2(g)B$. If an operator family $\mathfrak F_1$ is
transported to $\mathfrak F_2=\{BFB^{-1}:F\in\mathfrak F_1\}$,
then the two families have identical information and expressivity up to
this coordinate change. Replacing $\mathfrak F_2$ by a strict subset
is an additional operator restriction, not a consequence of changing basis.
\end{proposition}
\begin{proof}
Conjugation by $B$ is a bijection on the two operator families and
telescopes under composition. A compatible readout is transported by
composition with $B^{-1}$. Invertibility preserves distinguishability
of states. Restricting the image family removes maps from this bijection.
\end{proof}

Spherical coefficients and STF tensors exemplify equivalent carriers.
Conjugation matrices can also realize an entire degree range. However,
one fixed matrix multiplication ties path coefficients through
\eqref{eq:matrix-gamma}; scalar Gaunt multiplication omits additional
paths through \eqref{eq:gaunt}; scalar gating obeys
\eqref{eq:gate-span}. These are different restrictions.
Deeper compositions can increase capacity, but their efficiency and
approximation properties require additional analysis.

The converse caution matters equally. Absence of explicit high-degree
coefficients does not prove absence of high-degree geometric dependence.
Full vector collections, complete invariants, and nonlinear queries can
have substantial capacity. Any universality statement should identify
the input domain, group, output action, approximation topology, and
resources allowed to grow.

\begin{table}[tb]
\centering\small
\caption{Where geometry is retained and where restrictions enter. The rows
describe mechanisms; architectures can combine several.}
\label{tab:families}
\begin{tabularx}{\linewidth}{@{}P{.22\linewidth}YY@{}}
\toprule
Mechanism & Geometry retained & Main comparison condition\\\midrule
Invariant messages & Coordinates, graph, distances or angles & Aggregation,
locality, and access to coordinate derivatives\\
Scalar--vector states & Full or summarized vector collections & Which Gram
relations and geometric directions survive\\
Irrep / STF states & Selected degrees, parities, multiplicities & Allowed
paths, nonlinearities, and independent coupling weights\\
Group functions & Position and orientation arguments & Group/domain,
bandwidth, lifting and quadrature\\
Local frames & Moving bases plus local coordinates & Nondegenerate domain,
residual gauge, continuity\\
Geometric algebra & Multivectors of a specified algebra & Actual irrep
content, product restrictions, decoding\\
Matrix fusion & Conjugation-covariant matrix carriers & Structural constants,
path factorization, conversion cost\\
Implicit fields & Transforming latent state and query decoder & Latent
capacity, query budget, integral / spectral readout\\
\bottomrule
\end{tabularx}
\end{table}

\subsection{Orders and capacities that must not be conflated}

\begin{table}[tb]
\centering\small
\caption{Independent resource parameters. Their effects interact, but their
definitions are different.}\label{tab:resources}
\begin{tabularx}{\linewidth}{@{}P{.18\linewidth}P{.34\linewidth}Y@{}}
\toprule
Parameter & Meaning & What it controls\\\midrule
$\ell$, $L$ & Irrep degree, maximum retained degree & Angular type and
$2\ell+1$ components per copy\\
$k$ & Cartesian tensor rank & Number of spatial indices; usually
multiple irreps, with $3^k$ full entries\\
$\nu$ & Correlation/product order & Number of density factors before
coupling; body order under stated input assumptions\\
$T$ & Network depth & Compositions, receptive range, effective
nonlinear dependence\\
$C_{\ell,p}$ & Multiplicity & Number of independent copies of each
geometric type\\
$K$, $R_*$ & Dictionary size, factorization rank & Restricted representation
sets or multiplicity-weight ranks\\
$Q$ & Query / quadrature count & Observation and numerical integration cost\\
$N$, $E_{\rm graph}$ & Sites and edges & System and neighborhood workload\\
\bottomrule
\end{tabularx}
\end{table}

These distinctions resolve several apparent contradictions.
ACE can increase body order while keeping a scalar total output.
PaiNN can produce tensor outputs from vector factors without storing a
full higher-degree feature at every layer. A Clifford grade does not
equal an angular degree. A large dictionary of low-dimensional vectors
need not be cheaper than a fixed-bandwidth spectral array.
The concrete target and parameter growth determine the relevant question.

\subsection{Complexity is attached to a computational task}

\Cref{tab:complexity} fixes multiplicity unless stated otherwise and
isolates angular dependence. It is not a model ranking.
Conventional sparse magnetic-index CG contractions have $O(L^3)$
degree triples and $O(L^2)$ summation work per triple, giving a generic
$O(L^5)$ direct bound for contracted outputs.
The $O(L^6)$ naive dense count often quoted in the literature corresponds
to not using that magnetic selection sparsity.
Neither baseline is an unconditional lower bound.

\begin{table}[tb]
\centering\small
\caption{Angular task sizes and representative costs. Precomputation,
channels, graph size, and derivatives must be added where applicable.}
\label{tab:complexity}
\begin{tabularx}{\linewidth}{@{}P{.36\linewidth}P{.20\linewidth}Y@{}}
\toprule
Task & Size or cost & Conditions\\\midrule
One coefficient copy per degree & $\Theta(L^2)$ & Degrees $0,\ldots,L$\\
Generic direct sparse CG contraction & $O(L^5)$ & All admissible degree paths,
fixed multiplicities\\
Full uncontracted CG output & $\Theta(L^4)$ & Input-pair labels retained;
outputs through $2L$\\
Complete fast CG algorithm & $O(L^4\log^2L)$ & Fast transforms; task above
\citep{xie2026}\\
Aligned edge convolution & $O(L^3)$ & Edge-harmonic factor; required
filter degrees and $m$ range specified\\
Fixed-branch matrix product core & $O(L^3)$ & Matrix size $\Theta(L)$;
conversions excluded\\
Dense full coordinate conversion & $O(L^4)$ & Two spaces of dimension
$\Theta(L^2)$\\
Cached same-degree contraction & $O(L^2)$ & Fixed channels; coefficients
already available\\
Cached degree-wise scaling or gating & $O(L^2)$ & Weights already computed\\
Dictionary queries / inner products & $O(KQL)$ / $O(K^2L)$ & Stated STF
dictionary; construction excluded\\
\bottomrule
\end{tabularx}
\end{table}

The complete-output writing bound in \eqref{eq:full-cg-size} cannot be
applied to an algorithm asked only for a small contracted statistic.
Conversely, a layer returning $O(L^2)$ features has not produced the
same materialized output as all independent paths.
An aligned edge kernel also exploits geometric structure absent in
an arbitrary product of two feature states.
Measured hardware timing is indispensable at the small bandwidths common
in applications, where constants, memory access, batching, and fusion
can outweigh asymptotics \citep{xie2025}.

\subsection{Counterexamples locate a bottleneck}

The tetrahedral construction \eqref{eq:tetra-moment} separates first and
third angular moments. Its cubic polynomial is harmonic because every
coordinate appears to degree one. A representation retaining only the
neighbor vector sum cannot distinguish this directional response from
a zero response. Retaining a cubic moment or the full set avoids that
particular loss.
This does not prove that every scalar--vector graph model fails:
other coordinates and relations can survive, and geometry can be reinjected
at later layers. Nor does the example demand a nonzero force at a symmetric
center. Its stabilizer forbids a vector there.

The two-vector product supplies a second diagnostic.
An ordinary scalar spherical product misses the axial branch even
though the full product has one. A Clifford geometric product misses
the degree-two STF branch. A suitable matrix commutator retains an
axial relation but still has fixed structure constants.
Each example tests a specific operator property; none is a universal
performance ordering.

\subsection{Target-compatible readout}

\begin{table}[tb]
\centering\small
\caption{Output action and additional requirements. Equivalent nonlinear
constructions can provide these outputs even without a matching hidden block.}
\label{tab:readouts}
\begin{tabularx}{\linewidth}{@{}P{.23\linewidth}P{.30\linewidth}Y@{}}
\toprule
Target & Compatible information / map & Additional requirement\\\midrule
Ordinary scalar & $V_{0,+}$ or invariant contraction & Permutation-compatible
pooling where required\\
Polar vector & $V_{1,-}$ or covariant geometric synthesis & Direct prediction
does not imply conservativity\\
Axial vector & $V_{1,+}$ or correctly typed cross product & Determinant factor
under reflection\\
Rank-two STF tensor & $V_{2,+}$ and fixed STF basis & Five independent coordinates\\
General rank-two polar tensor & $V_{0,+}\oplus V_{1,+}\oplus V_{2,+}$ & Trace,
axial antisymmetric, and STF components\\
Absolute position & Translation-covariant anchor plus displacement & Affine
rather than linear action\\
Conservative force & Differentiable invariant energy and coordinates &
Differentiate the entire computation\\
Directional response & Field action and query decoder & Quadrature needed
only for integral / spectral outputs\\
\bottomrule
\end{tabularx}
\end{table}

A fixed linear readout must lie in
$\Hom_G(\cH,V_{\rm target})$.
For example $\Hom_{\SO(3)}(V_2,V_1)=\{0\}$, so no nonzero fixed linear
change of basis converts a degree-two feature into a vector.
Coupling it to an extra geometric vector or differentiating an energy
is a new equivariant operation. The statement also leaves room for
nonlinear readouts; it is specifically a restriction on fixed linear maps.
Readout analysis should precede comparisons that equate energy,
direct force, coordinate prediction, and tensor-property tasks.

\subsection{Numerical validation of the complete pipeline}

For a transformation $g$, measure
\begin{equation}\label{eq:numerical-error}
 \varepsilon_g(X)=
 \frac{\norm{F(gX)-g\cdot F(X)}}
 {\max(s_0,\norm{F(gX)},\norm{g\cdot F(X)})},
\end{equation}
with a declared reference scale $s_0>0$ in the output units.
The output action includes translation for positions.
Tests should separate rotations, reflections, permutations, and combined
transformations, using the actual claimed group.
Near-zero outputs require an absolute tolerance as well as normalized error.
Random tests detect implementation errors; a small sampled error does not
replace an operator proof.

The difficult cases follow directly from the constructions: nearly
collinear or rank-deficient neighborhoods, repeated covariance
eigenvalues, zero direction norms, cutoff crossings, neighbor ties,
periodic-cell transforms, and decoder homogeneous weights near zero.
Stochastic layers need compatible random choices to assess pathwise
equivariance. Quadrature methods need grid-refinement studies.
Force models need coordinate finite differences and, when they promise
an isolated invariant energy, net internal force and torque checks.
Direct force heads should not be credited with these extra guarantees
without evidence.

An experimental report should specify
$(N,E_{\rm graph},C,L,\nu,K,Q)$, batch size, dtype, hardware,
neighbor distribution, output type, and forward or training mode.
Timing includes geometry, harmonics, representation conversion,
aggregation, readout, and requested derivatives.
Operator-equivalent acceleration fixes the complete task and error
tolerance. Architecture tradeoffs instead fix dataset, task, and training
budget, then measure accuracy, time, and memory.
Published scores from different datasets or output definitions cannot
be pooled into a universal ranking.

\FloatBarrier
\subsection{Estimating approximate equivariance}
\label{sec:approximate}

Approximation can enter at different levels. A continuous equivariant map
may be implemented with finite quadrature or interpolation. A randomized
average may be equivariant only in expectation. Alternatively, the
architecture may deliberately relax symmetry constraints to model
imperfectly symmetric dynamics \citep{wang2022approx}.
These cases need different error statements. A restricted but legal
matrix product, or an exact projection onto degrees up to $L$, can remain
exactly equivariant while changing approximation capacity.
Expressive restriction is consequently not a numerical equivariance defect.

For an orthogonal output action and a group-invariant domain, define the
absolute defect
\begin{equation}
 \Delta_g[\widetilde F](X)
 =\norm{\widetilde F(gX)-\rho(g)\widetilde F(X)}.
\end{equation}
Coordinates should first be expressed relative to a covariant anchor when
using this linear-output formulation.
The following elementary estimates make the source and propagation of
error explicit; they are reference calculations rather than new
architecture-specific guarantees.

\begin{proposition}[Approximation error controls equivariance defect]
\label{prop:approx-defect}
Let $F$ be exactly equivariant and
$\norm{\widetilde F(X)-F(X)}\leq\delta(X)$ on the domain. Then
\begin{equation}\label{eq:approx-defect-bound}
 \Delta_g[\widetilde F](X)\leq\delta(gX)+\delta(X).
\end{equation}
In particular, a uniform approximation bound $\delta_Q$ yields an
absolute defect at most $2\delta_Q$ and a normalized defect in
\eqref{eq:numerical-error} at most $2\delta_Q/s_0$.
\end{proposition}
\begin{proof}
Insert $F(gX)=\rho(g)F(X)$ and apply the triangle inequality.
Orthogonality gives
$\norm{\rho(g)(F(X)-\widetilde F(X))}
=\norm{F(X)-\widetilde F(X)}$.
\end{proof}

For sphere integration, $\delta_Q$ is the error of the \emph{complete
vector-valued integrand}, including the test harmonics or moment tensor.
Exact integration of the original signal alone need not integrate its
nonlinear readout. For a degree-$r$ polynomial activation and bandwidth-$L$
input, exactness through degree $rL+L'$ suffices for output degree $L'$,
as in \cref{sec:efficient}. No corresponding finite-degree rule follows
for a general SiLU or ReLU activation.
Finite-grid residuals should therefore be measured under grid refinement.

\paragraph{Layerwise accumulation.}
Suppose layer $t$ has a uniform equivariance defect $\eta_t$ and is
$K_t$-Lipschitz on all states encountered in the paired transformed
computations. The final defect obeys
\begin{equation}\label{eq:layer-defect}
 \Delta_{\rm final}\leq
 \sum_{t=1}^{T}\eta_t\prod_{j=t+1}^{T}K_j .
\end{equation}
Indeed the discrepancy satisfies
$d_t\leq\eta_t+K_td_{t-1}$ with $d_0=0$.
Thus a small isolated-layer error need not remain equally small after
composition. Large Lipschitz factors near frame degeneracies or unstable
normalizations can amplify it. Bounds apply to the specified domains;
measured residuals on a finite set are not uniform certificates.

\paragraph{Sampling and deliberate relaxation.}
Let an unbiased Monte Carlo estimator $F_M$ of an exact equivariant
integral satisfy
$\mathbb E\norm{F_M(X)-F(X)}^2\leq V/M$, uniformly on the domain.
The squared triangle inequality gives
\begin{equation}\label{eq:mc-defect}
 \left(\mathbb E\Delta_g[F_M](X)^2\right)^{1/2}
 \leq2\sqrt{V/M}.
\end{equation}
This bound allows dependence between the two estimates.
For independent zero-mean estimation errors the bound improves to
$\sqrt{2V/M}$; compatible transformed samples can reduce it further.
Equivariance of the expectation does not assert equivariance of one
sample realization.
For the vector/STF2 moment pair used below, one uniform sphere sample
contributes
$Z(q)=(3q\,\sigma(f(q)),\frac{15}{2}\STF(q^{\otimes2})\sigma(f(q)))$.
Since $\norm{\STF(q^{\otimes2})}_F^2=2/3$ on $S^2$,
\begin{equation}
 \norm{Z(q)}^2=\frac{93}{2}|\sigma(f(q))|^2,\qquad
 V\leq\frac{93}{2}B^2
 \quad\text{if }|\sigma(f(q))|\leq B .
\end{equation}
This supplies an explicit worst-case variance bound for this readout;
it is not a fitted description of the measured percentile curves.

For a representative relaxed construction
$F_\lambda=F_{\rm eq}+\lambda r$, with $F_{\rm eq}$ equivariant,
\begin{equation}
 \Delta_g[F_\lambda](X)
 \leq|\lambda|(\norm{r(gX)}+\norm{r(X)}).
\end{equation}
A bounded residual therefore gives a quantitative control parameter.
A training penalty alone, without a certified residual bound, does not
establish a uniform guarantee. Deliberate symmetry breaking can be
appropriate when the complete target is only approximately symmetric;
the resulting predictive error and symmetry defect must be reported
separately. Finally, an output-value bound does not control force errors
obtained by differentiation: derivative readouts need corresponding
derivative-error or smoothness assumptions.

\subsection{A reproducible numerical illustration}
\label{sec:quadrature-study}

\begin{figure}[tb]
\centering
\includegraphics[width=\linewidth]{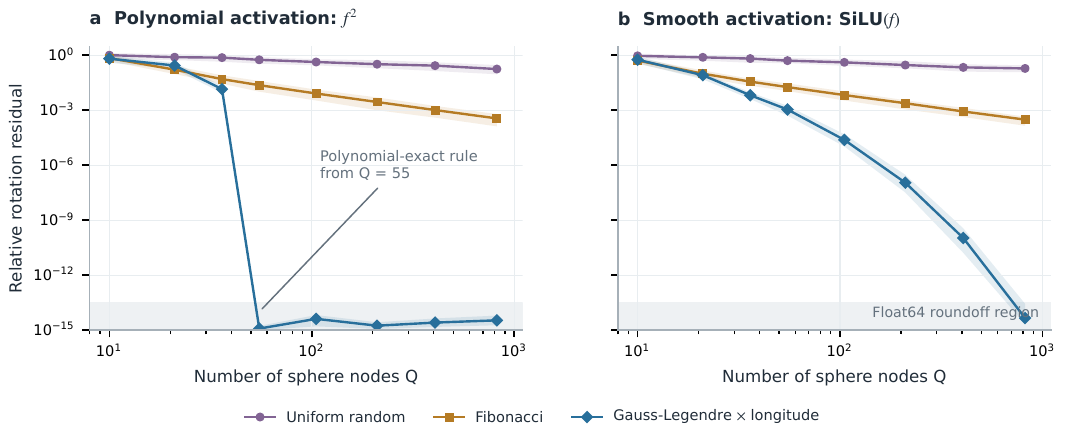}
\caption{Measured rotation defects for a controlled moment-readout
experiment. Each point uses eight analytic fields and the same 32 random
rotations, for 256 paired tests. Lines are medians and bands are empirical
10th--90th percentiles; the tests share rotations, so these are not
confidence intervals. Each rule uses the same number $Q$ of nodes at each
budget. Random grids are independently drawn for each field and budget,
then kept fixed within transformed pairs. Panel (a) has a polynomial
integrand of degree at most eight, making the product rule exact from
$Q=55$ in this rule family. Panel (b) uses SiLU and requires convergence
rather than a finite-degree guarantee. The shaded bottom region indicates
float64 roundoff scale; values below $10^{-15}$ are clipped only for
display. These are numerical integration experiments, not trained-model
accuracy or runtime comparisons.}
\label{fig:quadrature-errors}
\end{figure}

To isolate numerical effects, consider the degree-three scalar field
\begin{equation}\label{eq:study-field}
 f(q)=0.4+0.7b^\top q+1.2q^\top Aq+
 0.8\left[(t^\top q)^3-\frac35t^\top q\right],
\end{equation}
where $\norm b=\norm t=1$, $A$ is symmetric trace-free with
$\norm A_F=1$, and $q\in S^2$. Rotating $(b,A,t)$ to
$(Rb,RAR^\top,Rt)$ gives the exact pullback law.
The output consists of the normalized vector and STF2 moments
\eqref{eq:normalized-moment} of $\sigma(f)$, with direct-sum norm
$\sqrt{\norm v^2+\norm T_F^2}$.

We compare independent uniform-node quadrature, equal-weight Fibonacci
nodes, and a product of $n_\theta$ Gauss--Legendre nodes in
$z=\cos\theta$ with $n_\phi=2n_\theta+1$ equally spaced longitudes.
The tested budgets are
$Q\in\{10,21,36,55,105,210,406,820\}$.
Eight fields use normalized Gaussian vectors and symmetrized,
trace-removed Gaussian matrices. Thirty-two Haar-distributed rotations
are reused across fields. All calculations use float64 with seed
20261104, and the normalized residual uses $s_0=10^{-12}$.
The full nodes, field construction, loop order, and raw trial residuals
are reproducible from the accompanying script.

For $\sigma(f)=f^2$, the moment integrand has degree at most eight.
Every tested product rule with $n_\theta\geq5$ integrates it exactly in
exact arithmetic. The largest measured residual over those budgets is
$1.03\times10^{-14}$, consistent with floating-point evaluation.
For SiLU no finite exactness threshold is asserted. Separately refined
product rules with $n_\theta=28$ and $36$ agree in output norm within
$6.9\times10^{-15}$ on these eight inputs; this is an observed refinement
check, not a uniform error certificate.

The figure illustrates why sampling budget, nonlinear bandwidth, and
integration rule must accompany an approximate-equivariance claim.
Its conclusion concerns these analytic integrands and moment outputs.
The same curves cannot be assigned to full eSCN, EquiformerV2, or neural
field models, whose learned spectra, depth, normalization, and readouts
are different. Predictive accuracy, model training, hardware latency,
and conservativity are outside this controlled experiment.
\FloatBarrier

\section{Open problems and outlook}\label{sec:outlook}

The design space is broader than a choice between low and high angular
degree. The most useful next advances will identify which information and
interactions a target requires, then compute them reliably with a clearly
specified budget. Several problems follow from the distinctions developed
in this survey.

\paragraph{Approximation theory with resource bounds.}
Completeness in an unlimited basis and universality with growing networks
do not determine the cost of a fixed prediction error.
Sharper results should quantify dependence on angular bandwidth,
multiplicity, correlation order, neighborhood size, and conditioning.
For restricted matrix products and invariantly conditioned updates, an
especially useful result would describe how much depth or width is
required to reproduce a prescribed set of independent CG interactions.
Such a result would connect a layer-level restriction to a meaningful
whole-network comparison.

\paragraph{Target-dependent computation.}
Many applications require selected tensor contractions, a low-degree
response, or a small set of directions, rather than all intermediate
coupling paths. Algorithms should be analyzed for those outputs directly.
The complete-CG lower bound does not settle the complexity of contracted
or query-only tasks. Equally, a compact implicit decoder should be compared
against cached coefficients under the same query and contraction workload,
including the cost of producing its latent state.
Adaptive mixtures of explicit and implicit representations are a natural
direction when workloads vary across layers or observations.

\paragraph{Continuity and differentiability on symmetric strata.}
Equivariance remains meaningful at symmetric inputs even when a unique
frame does not exist. Weighted frames and stabilizer-aware constructions
provide ways to formulate continuous predictions, but differentiability
and stable coordinate derivatives require further conditions.
Future benchmarks should deliberately include paths through degeneracies
and changes of stabilizer, measuring gradient conditioning alongside
rotation error. This is especially relevant to force fields and
geometry optimization, where a discontinuity in the chosen coordinates
can be consequential even if it occurs on a small subset of inputs.

\paragraph{Symmetry matched to the physical target.}
Reflections, chirality, magnetic axial quantities, charged-system dipoles,
external fields, and anisotropic boundaries require different actions.
An architecture should encode the transformations that the complete
physical input supports. A blanket $\EE(3)$ label can hide omitted
parity types or a preferred upright direction.
Type-aware interfaces should expose these choices and make
incompatible readouts difficult to construct.

\paragraph{Additional structure beyond equivariance.}
Conservativity, locality, extensivity, conservation laws, and stability of
long-time dynamics are independent properties.
Energy gradients enforce one important relationship, at the price of
derivative computation and smoothness requirements. Direct vector heads
can be cheaper but need separate analysis of physical consistency.
The same distinction applies to differential constructions:
continuum identities require discretizations that preserve them to a
declared accuracy.

\paragraph{Comparable numerical and systems evidence.}
An efficient implementation should report the entire computation rather
than its most favorable kernel. Useful comparisons need both
operator-equivalent microbenchmarks and task-level accuracy--cost curves,
with outputs, paths, precision, hardware, and derivatives specified.
Independent equivariance error, discretization error, and predictive error
should be reported separately.
Providing basis conventions, generated coupling metadata, and reproducible
geometry preprocessing would make results easier to verify and reuse.

Equivariance supplies a transformation law, while a representation,
operator family, and readout determine how a model uses that law.
The correspondence between spherical coefficients, Cartesian tensors,
group functions, local frames, geometric algebras, and directional
decoders is most informative when their assumptions travel with it.
Treating those assumptions as part of an implementation supports more
precise mathematical claims and more useful choices for geometric
learning.

\appendix
\section{Basis conventions and low-order identities}\label{app:conventions}

\subsection{Complex spherical vector coordinates}

To distinguish a basis transformation from a component transformation,
let the columns of $E_{\rm cart}$ be the Cartesian basis and define
\begin{equation}
 U=\begin{pmatrix}
 -1/\sqrt2&-\mathrm i/\sqrt2&0\\
 0&0&1\\
 1/\sqrt2&-\mathrm i/\sqrt2&0
 \end{pmatrix},\qquad
 E_{\rm sph}=E_{\rm cart}U^\top .
\end{equation}
Writing the same geometric vector as $E_{\rm cart}v_{\rm cart}
=E_{\rm sph}v_{\rm sph}$ gives
\begin{equation}
 v_{\rm sph}=\overline Uv_{\rm cart},\qquad
 v_{\rm cart}=U^\top v_{\rm sph},\qquad
 D^1(R)=\overline U R U^\top .
\end{equation}
Thus the ordered components are
$(-(v_x-\mathrm i v_y)/\sqrt2,v_z,(v_x+\mathrm i v_y)/\sqrt2)$.
A rotation around $z$ by $\alpha$ acts as
$\diag(e^{-\mathrm i\alpha},1,e^{\mathrm i\alpha})$.
For a real vector, $v_{-1}=-\overline{v_{+1}}$ and $v_0$ is real.
Using $Uv$ as the component convention is also possible, but requires the
corresponding changes to basis vectors, representation matrices, and CG
tensors.

\subsection{An orthonormal STF basis}\label{app:stf}

For $\ell=2$, choose
\begin{align}
 B_1&=\diag(1,-1,0)/\sqrt2,&
 B_2&=\diag(-1,-1,2)/\sqrt6,\\
 B_3&=(e_xe_y^\top+e_ye_x^\top)/\sqrt2,&
 B_4&=(e_xe_z^\top+e_ze_x^\top)/\sqrt2,\\
 B_5&=(e_ye_z^\top+e_ze_y^\top)/\sqrt2.&&
\end{align}
These matrices are symmetric, trace-free, and satisfy
$\tr(B_m^\top B_n)=\delta_{mn}$. The corresponding readout is
\begin{equation}
 Q=\begin{pmatrix}
 q_1/\sqrt2-q_2/\sqrt6&q_3/\sqrt2&q_4/\sqrt2\\
 q_3/\sqrt2&-q_1/\sqrt2-q_2/\sqrt6&q_5/\sqrt2\\
 q_4/\sqrt2&q_5/\sqrt2&2q_2/\sqrt6
 \end{pmatrix}.
\end{equation}
Its inverse is $q_m=\tr(B_m^\top Q)$.
For a general rank-$\ell$ orthonormal STF basis, isotropic sphere integration
gives
\begin{equation}
 \int_{S^2}(B_m^{(\ell)}:u^{\otimes\ell})
              (B_n^{(\ell)}:u^{\otimes\ell})\dd\Omega(u)
 =\frac{4\pi\,\ell!}{(2\ell+1)!!}\delta_{mn},
\end{equation}
which proves the normalization in \eqref{eq:stf-harmonic}.

\subsection{The three outputs of a vector tensor product}\label{app:vector-product}

For polar vectors $a,b$, define
\begin{equation}\label{eq:vector-cg}
 s=\frac{a^\top b}{\sqrt3},\quad
 w=\frac{a\times b}{\sqrt2},\quad
 Q=\frac{ab^\top+ba^\top}{2}-\frac{a^\top b}{3}\Id .
\end{equation}
These are the $0_+$, $1_+$, and $2_+$ outputs of $1_-\otimes1_-$.
With $[w]_\times v=w\times v$,
\begin{equation}\label{eq:vector-reconstruct}
 ab^\top=\frac{s}{\sqrt3}\Id-\frac{[w]_\times}{\sqrt2}+Q,\qquad
 \norm a^2\norm b^2=s^2+\norm w^2+\norm Q_F^2 .
\end{equation}
The minus sign in the antisymmetric term follows from
$[a\times b]_\times=ba^\top-ab^\top$.
The normalized axial coordinate in \eqref{eq:matrix-readout} is therefore
$a_{\rm matrix}=-w$ for this particular matrix $ab^\top$.
CG libraries can choose the opposite phase for the axial channel, with no
change to the representation when all conversions are consistent.

\subsection{Solid harmonics and division-free directional kernels}
\label{app:solid}

Let $H_\ell(v)=\STF(v^{\otimes\ell})$ and
$K_\ell(v,w)=H_\ell(v):H_\ell(w)$.
For nonzero arguments the addition theorem gives
\begin{equation}\label{eq:solid-kernel}
 K_\ell(v,w)=\frac{\ell!}{(2\ell-1)!!}
   (\norm v\norm w)^\ell
   P_\ell\left(\frac{v^\top w}{\norm v\norm w}\right).
\end{equation}
Set $t=v^\top w$ and $s=\norm v^2\norm w^2$.
Multiplying the Legendre recurrence by its normalization gives the polynomial
recurrence
\begin{equation}\label{eq:solid-recurrence}
 K_0=1,\quad K_1=t,\quad
 K_{\ell+1}=tK_\ell-\frac{\ell^2}{(2\ell-1)(2\ell+1)}sK_{\ell-1}.
\end{equation}
Hence $K_2=t^2-s/3$ and $K_3=t^3-3st/5$.
This form extends to zero vectors without division or a directional
normalization. Its smoothness does not guarantee the smoothness of a surrounding
radial network that separately uses a nonsmooth norm.

\subsection{Implementation conventions that must travel together}

\begin{longtable}{@{}P{.21\linewidth}P{.73\linewidth}@{}}
\toprule
Object & Required convention\\\midrule\endhead
Harmonics & Real or complex basis; $m$ ordering; phase; normalization; active
rotation and function pullback.\\
Couplings & Input/output index order; basis conversions; parity; path weights
and multiplicity connectivity.\\
Cartesian readout & STF basis order and norm; sign of the axial identification;
ordinary tensor or pseudotensor.\\
Local frames & Columns or rows; residual gauge; handedness; degeneracy domain
and continuity of any selection rule.\\
Derivatives & Differentiated coordinates; centering and chain rule; cutoff
smoothness; derivative order required during training.\\
Quadrature & Nodes and weights; exact integration space; nonlinear bandwidth
growth; convergence under refinement.\\
Geometry & Neighbor rule, ties, periodic images, and simultaneous cell
transformation; any external field action.\\
\bottomrule
\end{longtable}

\section{Additional construction details}\label{app:details}

\subsection{Radial filters and normalized SOAP kernels}

Radial basis indices are invariant function-channel indices.
A Gaussian expansion and cutoff filter can be written
\begin{equation}
 b_n(d)=\exp[-\beta_n(d-\mu_n)^2],\qquad
 w(d)=f_{\rm cut}(d)\operatorname{MLP}(b(d)).
\end{equation}
The cutoff and nonlinearities require the differentiability demanded by
the requested derivatives; radial resolution does not create a nontrivial
rotation representation.

For radial functions orthonormal under $r^2\dd r$ and normalized Haar
measure, the quadratic SOAP overlap kernel is
\begin{equation}\label{eq:soap-kernel}
 k(i,j)=\int_{\SO(3)}
 \left|\int_{\R^3}\rho_i(r)\rho_j(R^{-1}r)\dd r\right|^2\dd R
 =\sum_{nn'\ell}p_{i,nn'\ell}p_{j,nn'\ell}.
\end{equation}
Expand the inner overlap as
$\sum_{n,\ell}c_{i,n\ell}^\top D^\ell(R)c_{j,n\ell}$ and apply
\begin{equation}
 \int D^\ell_{ab}(R)D^{\ell'}_{cd}(R)\dd R
 =\frac{\delta_{\ell\ell'}\delta_{ac}\delta_{bd}}{2\ell+1}.
\end{equation}
This proves \eqref{eq:soap-kernel} with the normalization in
\eqref{eq:soap}. Truncated versions require the same truncation on both
sides. Summing species overlaps before squaring produces cross-species
power-spectrum terms.
A common normalized kernel is
$\widehat k(i,j)=[k(i,j)/\sqrt{k(i,i)k(j,j)}]^\zeta$ with positive
self-overlaps, giving regression energy
$\widehat E_i=\sum_a\alpha_a\widehat k(i,a)$.
Positive integer $\zeta$ has the usual positive-semidefinite interpretation;
other exponents require separate positivity conditions. Empty-neighborhood
conventions precede normalization.

\subsection{Directional bases, triplets, and torsions}

A radial Bessel-type basis is
$b_n(d)=f_{\rm cut}(d)\sin(n\pi d/r_c)/d$.
Its zero-distance limit exists, although a unit edge direction still does not.
Combined directional bases take the structural form
\begin{equation}
 s_{\ell n}(d,\theta)=N_{\ell n}f_{\rm cut}(d)
 j_\ell(z_{\ell n}d/r_c)P_\ell(\cos\theta),
\end{equation}
with spherical Bessel zero $z_{\ell n}$ and normalization $N_{\ell n}$.
A DimeNet-type bilinear interaction resolves the kernel shorthand as
\begin{equation}
 u_{k\to j}=W_mm_{k\to j}\odot W_rb(d_{kj}),\qquad
 a_{j\to i,c}=\sum_{k\ne i}\sum_{a,b}\Theta_{cab}
 u_{k\to j,a}[W_ss(d_{kj},\theta_{kji})]_b .
\end{equation}
Variant-specific bottlenecks and residual blocks remain architectural
choices. Using cosines directly can avoid unnecessary inverse-cosine
derivative singularities, while normalization still needs treatment.

For four sites $(c,a,b,d)$, let $\phi_{cab}$ and $\phi_{abd}$ be angles
at their middle indices. One unsigned torsion convention is
\begin{equation}
 n_1=(x_c-x_a)\times(x_b-x_a),\quad
 n_2=(x_a-x_b)\times(x_d-x_b),\quad
 \cos\theta_{cabd}=\frac{n_1^\top n_2}{\norm{n_1}\norm{n_2}} .
\end{equation}
Axial plane normals have an ordinary invariant inner product.
A signed torsion sine instead carries odd reflection parity.
Collinear triples have no defined torsion.
These conventions connect continuous angular filters to discrete tuple
implementations.

\subsection{STF direction tensors through degree three}

For a unit direction,
\begin{equation}
 [H_2(u)]_{ab}=u_au_b-\frac{\delta_{ab}}3,\qquad
 [H_3(u)]_{abc}=u_au_bu_c-
 \frac{u_a\delta_{bc}+u_b\delta_{ac}+u_c\delta_{ab}}5 .
\end{equation}
For a general $v$, the degree-three correction has an extra
$\norm v^2$. Direct contraction proves the trace conditions.
STF projection commutes with orthogonal transformations because
symmetrization and contraction with the Kronecker metric do.
For complex orthonormal CG tensors,
\begin{equation}
 \sum_{m_1,m_2}
 C^{\ell m}_{\ell_1m_1,\ell_2m_2}
 \overline{C^{\ell'm'}_{\ell_1m_1,\ell_2m_2}}
 =\delta_{\ell\ell'}\delta_{mm'} .
\end{equation}
Conjugation remains necessary after arbitrary complex basis changes.
Keeping only selected output degrees is a projection.

\subsection{Spin generators and structured Casimir application}

For $m=-j,\ldots,j$,
\begin{equation}
 J_z|m\rangle=m|m\rangle,\qquad
 J_\pm|m\rangle=\sqrt{(j\mp m)(j\pm m+1)}|m\pm1\rangle .
\end{equation}
$J_x=(J_++J_-)/2$ and $J_y=(J_+-J_-)/(2\mathrm i)$ are banded.
The double commutator can thus be applied to an $n\times n$ matrix in
$O(n^2)$ operations. Horner evaluation or a stable recurrence gives
$O(qn^2)$ for a degree-$q$ filter.
The Hilbert--Schmidt identity
$\ip A{\mathcal C A}=\sum_a\norm{[J_a,A]}_F^2\geq0$
proves positivity. High-degree filters need spectral scaling and numerical
conditioning rather than unconditioned monomial evaluation.

\subsection{A precise channel-rank restriction}

For a fixed angular path,
$W_{c_1c_2c_3}=\sum_{r=1}^{R_*}A_{c_3r}B_{rc_1}C_{rc_2}$
implies
\begin{equation}
 \rank W_{(c_3),(c_1,c_2)}\leq R_* .
\end{equation}
Each summand is rank one in this flattening; larger target rank cannot be
represented exactly. This concerns a specified path. Independent path
sums and added branches change the rank count, while further angular
factorization is an additional constraint.

\subsection{Scalar attention in high-degree channel layouts}

For a GotenNet-style layout $X_i^\ell\in\R^{(2\ell+1)\times C}$,
scalar node and edge states can generate
\begin{equation}
 q_i=W_qh_i,\quad k_j=W_kh_j,\quad
 s_{ij}=q_i^\top(k_j\odot\sigma(W_et_{ij})),\quad
 \alpha_{ij}=\operatorname{softmax}_j(s_{ij}).
\end{equation}
Modulation occurs in scalar channel space, and invariant attention and
radial features generate geometric-message coefficients.
The diagonal Gram-entry vector has coordinates
$\sum_{\ell,m}Q^\ell_{i,mc}K^\ell_{j,mc}$.
The full matrix $\sum_\ell(Q_i^\ell)^\top K_j^\ell$ has two channel
indices instead. Both are invariant, but their downstream dimensions
and costs differ.

\bibliographystyle{plainnat}
\bibliography{references}
\end{document}